\documentclass{article}

\usepackage{microtype}
\usepackage{graphicx}
\usepackage{booktabs,multirow,tabularx,array,makecell}
\usepackage{float}
\usepackage{capt-of}
\usepackage{placeins}
\usepackage{enumitem}
\usepackage{algorithm}
\usepackage{algorithmic}

\usepackage{amsmath,amssymb,mathtools,bm}

\usepackage{hyperref}

\usepackage[preprint]{icml2027}
\hypersetup{
  pdftitle={EEG-Council: Knowledge-Constrained and Audited Multi-Agent Systems for Trustworthy EEG Analysis},
  pdfauthor={Wenjun Ma, Changde Du, Dinggang Shen, Huiguang He},
  pdfsubject={Preprint}
}

\graphicspath{{img/}}
\usepackage{xspace}

\makeatletter
\let\origtable\table
\let\endorigtable\endtable
\renewenvironment{table}[1][t]{\begin{table*}[t]}{\end{table*}}
\makeatother

\icmltitlerunning{EEG-Council: Knowledge-Constrained and Audited Multi-Agent Systems for Trustworthy EEG Analysis}

\newif\ifcameraready
\camerareadytrue
\begin{document}

\twocolumn[

  \icmltitle{EEG-Council: Knowledge-Constrained and Audited
  Multi-Agent Systems for Trustworthy EEG Analysis}

  \icmlsetsymbol{equal}{*}

  \begin{icmlauthorlist}
    \icmlauthor{Wenjun Ma}{a,b,c}
    \icmlauthor{Changde Du}{b}
    \icmlauthor{Dinggang Shen}{a,c}
    \icmlauthor{Huiguang He}{a,b}
  \end{icmlauthorlist}

  \icmlaffiliation{a}{School of Biomedical Engineering, ShanghaiTech University, Shanghai, China}
  \icmlaffiliation{b}{NeuBCI, Institute of Automation, Chinese Academy of Sciences, Beijing, China}
  \icmlaffiliation{c}{IDEA Lab, ShanghaiTech University, Shanghai, China}

  \icmlcorrespondingauthor{Changde Du}{changde.du@ia.ac.cn}
  \icmlcorrespondingauthor{Dinggang Shen}{dgshen@shanghaitech.edu.cn}
  \icmlcorrespondingauthor{Huiguang He}{huiguang.he@ia.ac.cn}

  \icmlkeywords{EEG analysis, LLM agents, knowledge-driven methods,
               traceable analysis, reproducible evaluation}

  \vskip 0.3in
]

\printAffiliationsAndNotice{}

\begin{abstract}
EEG analysis has long relied on manual feature and model selection, while pretraining-based 
routes demand large-scale data and compute. We present EEG-Council, an end-to-end, traceable, 
low-cost agent team for EEG analysis: it writes human knowledge as testable rules and a candidate 
space, completes the full pipeline from data reading and preprocessing to analysis under frozen 
preprocessing and splits, audits every run with two in-loop and one release-time audit, and supports automatic approval by an authorized agent or approval by a 
human. On nine EEG datasets, EEG-Council performs no representation pretraining and relies on 
lightweight models with 382--3,992 parameters (or tens of thousands to about a hundred thousand 
tree nodes) on a single CPU. It ranks first or near the top on most tasks and is broadly comparable 
to large-scale pretrained foundation models, while gaps remain on rare events, cross-subject transfer, 
and tasks with strong patient heterogeneity. Each run records its rules, run configuration, split and 
metrics, so a result can be traced item by item. \ifcameraready
Open source software implementing the system design, together with the experimental environment,
is publicly available at \url{https://github.com/wwiinndd/EEGC}.
\else
Open source software implementing the system design, together with the experimental environment,
will be released publicly at \url{https://anonymous.4open.science/r/EEGC-DEBF/}.
\fi

\end{abstract}

\begin{figure}[t]
  \centering
  \includegraphics[width=0.95\linewidth]{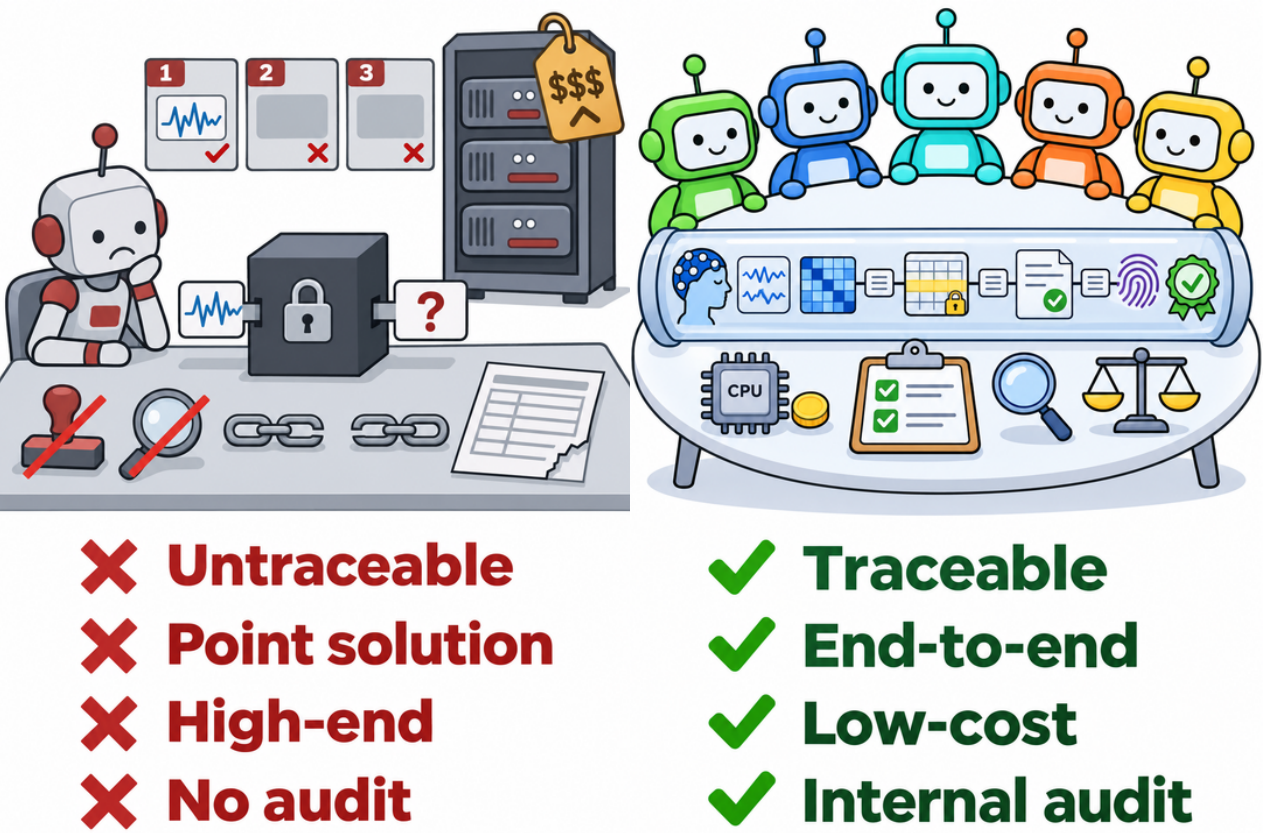}
  \caption{Typical single-agent EEG pipelines versus EEG-Council. In the single agent the
  analysis decision lives inside the model, so it is untraceable item by item, a point solution,
  high-end and unaudited; the council keeps the decision in a rule set, so every result traces
  back to its rule, run and split, and is end-to-end, low-cost and internally audited.}
  \label{fig:teaser}
\end{figure}

\section{Introduction}
\label{sec:intro}

\begin{figure*}[t]
  \centering
  \includegraphics[width=0.98\linewidth]{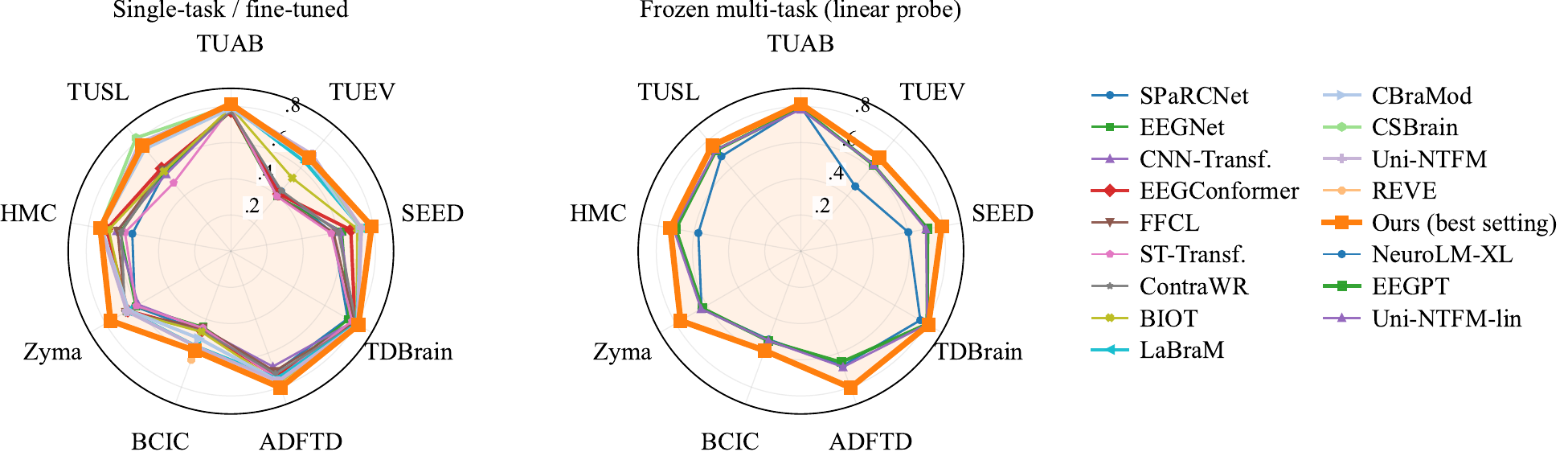}
  \caption{Nine-task radars. Left: ours against single-task and fine-tuned models; right: ours against frozen multi-task pretrained models used as linear probes.}
  \label{fig:radar-pair}
\end{figure*}

Brain--computer interfaces have developed rapidly in recent years, and EEG signals are now used in a wide range of applications. EEG is non-invasive, inexpensive to acquire, and has high temporal 
resolution, which makes it suitable for long-duration, large-sample recordings. It plays an important role in emotion recognition~\cite{zheng2017seed}, motor-imagery decoding~\cite{ang2008fbcsp}, 
and clinical abnormality reading~\cite{obeid2016tuh}, among other areas.

EEG analysis commonly relies on classical tools such as band-power features derived from event-related desynchronization and
 synchronization (ERD/ERS)~\cite{pfurtscheller1999erd}, common spatial patterns (CSP)~\cite{blankertz2008optimizing}, filter-bank CSP (FBCSP)~\cite{ang2008fbcsp}, and
  covariance matrices combined with the Riemannian tangent space~\cite{congedo2017riemannian}. On the learning side, models such as BENDR~\cite{kostas2021bendr} and Neuro-GPT~\cite{cui2023neurogpt} depend on large-scale pretraining, whereas EEG-NeXt~\cite{demir2022eegnext} is a lightweight convolutional network that requires no pretraining. The classical tools depend on manual operation and human 
  experience, whereas the pretraining route needs substantial compute and data before it performs well. In parallel, agent techniques are developing quickly and have shown the potential
   to complete many tasks on the basis of human experience, for example the automated research system AI Scientist~\cite{lu2024aiscientist}, the chemistry tool-using ChemCrow~\cite{bran2023chemcrow}, and 
   the software-engineering agent SWE-agent~\cite{yang2024sweagent}. 
   
   Consider a clinical or cognitive-neuroscience team facing several EEG batches: every new task requires redesigning features, 
   retraining models, and redoing quality control; the cost is high, and the process often lacks step-level records, so the classification is hard to trace, review, or audit. Deep learning reduces 
   manual feature engineering but needs large-scale pretraining and compute, still requires task-specific adaptation, and remains largely black-box. Existing agent pipelines automate orchestration 
   but often delegate the final decision to a deep model, narrow the task, and break the audit chain. We therefore design an automated signal-analysis scheme in which agents supervise a team of agents 
   that performs the concrete analysis, starting from human experience and human collaboration so that long-term automated work and evolution become possible. The method completes the full pipeline from 
   data reading and preprocessing to classification, adapts across EEG tasks, and runs on a single CPU. We call it EEG-Council, an analysis council of agents; here \emph{all-in-one} means that the full 
   pipeline from data reading and preprocessing to analysis is connected. Approval can be automatic by an authorized agent or performed by a human, with the human retaining final responsibility.
   Figure~\ref{fig:teaser} contrasts this design with the typical single-agent pipeline.
   Each row of the figure is one of these choices made concrete: the decision lives in a rule set rather than inside a model, the pipeline runs end to end, the models stay shallow enough for one CPU, and two auditors, a release-time audit, and the human sign off.

Our contributions are as follows.

\begin{enumerate}[leftmargin=*]
  \item We design an automated signal-analysis method that completes data reading, preprocessing, and classification on its own.
  \item The method is extensible: if an EEG task has sufficient human experience, it can adapt automatically.
  \item We explore agents performing signal analysis without deep-learning classifiers; no large-scale pretraining is needed, the tools are lightweight, and the results are strong.
  \item We design an agent-supervised topology and record agent behaviour, so the analysis process can be traced and reviewed.
  \item On tasks from nine datasets we obtain strong results, with clear leads on some datasets and an overall advantage (Figure~\ref{fig:radar-pair}).
\end{enumerate}

The remainder of the paper reviews related work (Section~\ref{sec:rw}), describes the system (Section~\ref{sec:system}), and reports the setup, results and analysis (Section~\ref{sec:setup}) before concluding (Section~\ref{sec:conclusion}). Appendix~A gives per-dataset preprocessing, the execution environment, an end-to-end case and observations on human--agent collaboration; Appendix~B gives the final plans, dataset scale and splits, metric definitions, detailed metric tables, the traceability record and the remaining figures.

\section{Related Work}
\label{sec:rw}
\begin{figure*}[t]
  \centering
  \includegraphics[width=1.0\linewidth]{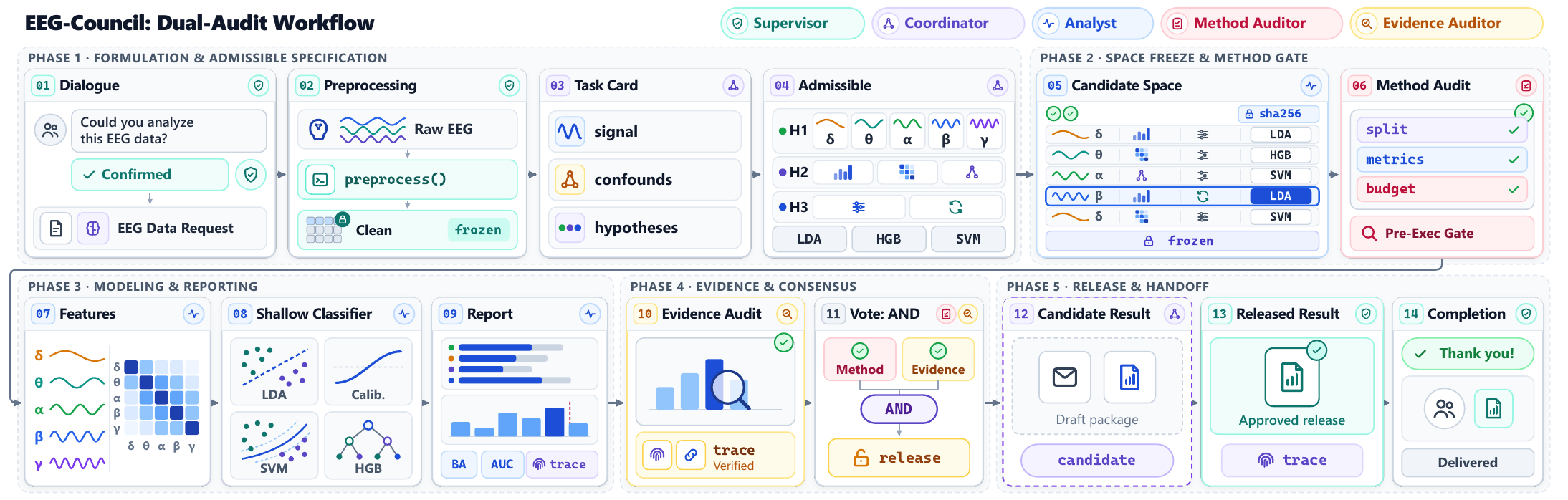}
  \caption{Structure of EEG-Council, traced along one request through five phases (cards 01--14).
Phase~1, formulation and admissible specification (01--04): the human lead asks whether the EEG
may be analysed, the Supervisor confirms and the preprocessing pipeline is frozen; the task
card records the signal, its confounds and the falsifiable hypotheses, and the admissible
mapping links each hypothesis to bands, feature families, filters and classifiers.
Phase~2, space freeze and method gate (05--06): the candidate space is indexed and frozen by a
sha256 hash, and the Method Auditor checks the split, the pre-registered metrics and the
budget before execution (protocol verified). Phase~3, modeling and reporting
(07--09): features (spectral bands, connectivity) and a shallow classifier (LDA, calibration,
kernel SVM, tree ensemble) produce a report with BA, AUC and a trace. Phase~4, evidence and
consensus (10--11): the Evidence Auditor verifies the provenance chain of the trace, and
Vote:AND releases the case only when both the method and evidence audits pass.
Phase~5, release and handoff (12--14): the candidate result becomes the released result and
is delivered to the user; the Supervisor's process audit is part of this release step (13). The badges follow one recorded run, and the colour-coded
role chips (legend, top right) mark the agent acting at each step.}
\label{fig:asa}
\end{figure*}

EEG foundation models are pretrained on large EEG corpora and transferred to downstream tasks,
from LaBraM, BIOT, EEGPT and CBraMod to CSBrain, REVE, NeuroLM and Uni-NTFM, and more recently
the Universal Brain Model (UBM)~\cite{banville2026ubm} and OmniEEG~\cite{omniintel2026omnieeg};
Appendix~\ref{app:rw-foundation} reviews them. We evaluate the public UBM-Base and
OmniEEG-0.1-Large checkpoints in Table~\ref{tab_r1}. We do not pretrain a deep model: the whole
procedure runs on a single CPU, and the heaviest task has a single-fold peak memory of 8.7 GB.

Agentic EEG pipelines also automate parts of this analysis: EEGAgent~\cite{zhao2026eegagent},
Agentic EEG Pipeline Synthesis~\cite{higashionna2026agentic},
NeuroWeaver~\cite{wang2026neuroweaver}, AutoMI~\cite{zhao2026automi} and
EEG-AI~\cite{abdou2026eegai}. Appendix~\ref{app:rw-agents} reviews each work and contrasts its
task coverage and final decision authority with our design.

A third line asks when expert knowledge helps; Appendix~\ref{app:rw-knowledge} reviews this line of
work. We write knowledge as a readable library of prior rules and a candidate space, and let the
agents make the design decisions inside that space, with humans reviewing up front.

\section{Method}
\label{sec:system}

\subsection{The EEG-Council System: Analysis Team and Supervisor}
\label{sec:composition}

This section describes the structure of EEG-Council, shown in Figure~\ref{fig:asa}, which
replays a single request through five phases: formulation and admissible specification, space
freeze and method gate, modeling and reporting, evidence and consensus, and release and
handoff. Every hand-off is recorded, so each message stays addressable and replayable. The system has five agents: a Supervisor and four team roles.
The Supervisor is an independent supervisory agent: it monitors the run and is the human--agent interface; after Vote:AND, as part of the release step, it runs the process audit, checking the run's records against the task card (plan, split, budget, metrics, trace) and returning the result only when no blocking finding remains.
The Coordinator receives the data together with the Supervisor's guidance and produces an analysis plan. It also packages the candidate result into a draft (card 12) and forwards it to the release step. The Analyst executes the plan and
produces a candidate report; it also drafts candidate rules from the corpus, which the
Evidence Auditor reviews before an authorized agent or the human approves and freezes them. The Method Auditor audits the plan for methodological soundness (splits, metrics) before
execution, and the Evidence Auditor audits the candidate report for evidential traceability.
When both audits pass, Vote:AND advances the case to this release step; otherwise the case is sent back within the \texttt{max\_revision\_rounds} budget, and exhausting it counts as a failure. An authorized agent or the human approves the released result and retains final authority.

\subsection{Feature Processing and Analysis Methods}
\label{sec:analysis-methods}

\begin{figure}[t]
  \centering
  \includegraphics[width=0.98\linewidth]{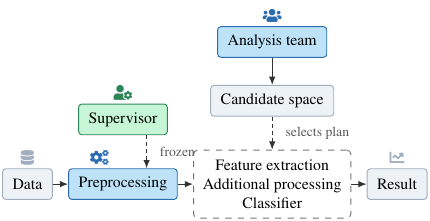}\\[1pt]
  {\footnotesize (a) Data flow through the system}\\[3pt]
  \includegraphics[width=0.95\linewidth]{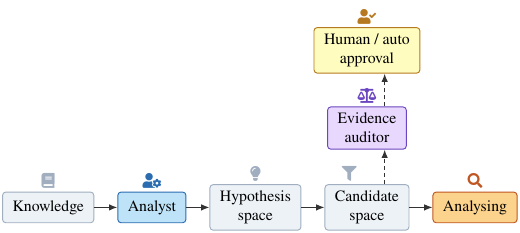}\\[1pt]
  {\footnotesize (b) From knowledge to a candidate space}
  \caption{System data flow and knowledge-to-space mapping. (a) Data flow: data are preprocessed
  by the frozen primitives under the Supervisor; the analysis team selects a plan from the
  candidate space; execution is feature extraction, additional processing and a classifier; the
  output is per-unit predictions. (b) From knowledge to a candidate space: the Analyst turns
  knowledge into falsifiable hypotheses, which are mapped to a candidate space; the Evidence
  Auditor reviews the space, and the human or an authorized agent approves it before analysis
  starts.}
  \label{fig:dataflow}
  \label{fig:space}
\end{figure}

The data path (Figure~\ref{fig:dataflow}) follows the data
rather than the control flow. Data enter as a
read-only copy and are transformed only by the frozen preprocessing primitives, which belong
to the Supervisor and the human (Section~\ref{sec:datasets}). From that point on
the signal itself is not modified by the agents: the analysis team only selects one plan from
the candidate space, and execution applies the selected primitives in a fixed order --- feature
extraction, additional processing such as normalisation or self-training, and a classifier ---
and emits per-unit predictions. The order is fixed so that every number in a report can be
traced back to the plan and to the primitive that produced it.

The analysis team does not train deep classifiers. Its design of a method is not an open
search: for each task, domain knowledge is first written as falsifiable hypotheses, the
hypotheses are mapped to a candidate space, and only that space is searched.

The candidate space is constructed from knowledge. A task card records the dataset's signal
structure, its confounds and a set of falsifiable hypotheses, each carrying literature or
domain evidence; through a hypothesis-to-space mapping the card specifies which bands,
feature families and classifiers are admissible for testing those hypotheses. Bands come
from ERD/ERS and rhythm studies (mu/beta for motor imagery~\cite{pfurtscheller2006mu},
delta/sigma for sleep~\cite{chapman2025sleepbands}, frontal alpha for
emotion~\cite{zheng2017seed}), feature families from covariance and Riemannian tangent-space
work~\cite{congedo2017riemannian}, spatial filters from CSP~\cite{blankertz2008optimizing} and
Euclidean alignment~\cite{he2020euclidean}, and classifiers are restricted to shallow models
(LDA, logreg, HGB, ExtraTrees, SVM)~\cite{pedregosa2011sklearn}. The candidate space is frozen before selection
(\texttt{spaces/<id>.yaml} with a recorded sha256; Figure~\ref{fig:space}) and is reviewed
independently for falsifiability of the hypotheses and executability of the mapping, so every plan in the
space traces back to a hypothesis rather than being an enumerated combination. The space is not fixed once and for all: as rules and evidence evolve it can add or remove plans across rounds, each round freezing a new sha256; the test set never participates in space iteration, and a reported result corresponds to the space version of its round.

Inside the candidate space every primitive keeps its standard definition; the estimators are
collected in Appendix~\ref{app:estimators}. The system contributes the symbolic process that
turns a request into a frozen, auditable report. An analysis unit is
$X\in\mathbb{R}^{C\times T}$ ($C$ channels, $T$ samples) with label $y\in\{1,\dots,K\}$, and
the task card freezes the development set $\mathcal{D}_{\mathrm{dev}}$.

A request is the pair $(\mathcal{D},\tau)$, where $\tau=(\mathcal{S},\mathcal{M},\mathcal{B})$
fixes the splits $\mathcal{S}=(\mathcal{S}_{\mathrm{tr}},\mathcal{S}_{\mathrm{dev}},\mathcal{S}_{\mathrm{te}})$,
the metric set $\mathcal{M}$ and the budget $\mathcal{B}$. The Supervisor admits the request
and binds it to a frozen preprocessing map $\Phi_\sigma$ indexed by a space version $\sigma$.
The data path is a fixed composition of the selected primitives,
\begin{equation}
\label{eq:datapath}
\tilde X=\Phi_\sigma(X),\qquad
r_\pi=\big(c_\theta\circ g_\theta\circ f_\theta\big)(\tilde X),
\end{equation}
with $f_\theta$ extracting features, $g_\theta$ optional additional processing (normalisation,
self-training) and $c_\theta$ a shallow classifier; the order is fixed, so $r_\pi$ decomposes
into the three stages.

The task card maps the hypotheses to a plan set that is frozen before any selection:
\begin{equation}
\label{eq:plan}
\begin{aligned}
\Pi_\tau=\big\{ &\pi=(b,f,g,c,\theta): b\in\mathcal{B}_R,\ f\in\mathcal{F}_R,\\
& g\in\mathcal{G}_R,\ c\in\mathcal{C}_R,\ \theta\in\Theta_\pi\big\},\\
h(\Pi_\tau) &= \operatorname{sha256}(\Pi_\tau).
\end{aligned}
\end{equation}
where the admissible bands $\mathcal{B}_R$, feature families $\mathcal{F}_R$, processing steps
$\mathcal{G}_R$ and classifiers $\mathcal{C}_R$ are drawn from the rule library $R$.
Selection exhausts this frozen space on development data alone,
\begin{equation}
\label{eq:select}
\pi^{\star}=\arg\max_{\pi\in\Pi_\tau}M_{\mathrm{dev}}(\pi),\qquad
M_{\mathrm{dev}}(\pi)=\mathcal{M}\big(r_\pi(\mathcal{S}_{\mathrm{dev}})\big),
\end{equation}
and neither $\Pi_\tau$ nor $\pi^{\star}$ changes afterwards. The two audits are predicates on
the plan and on the result, and a case is released only when both return one:
\begin{equation}
\label{eq:gate}
\begin{aligned}
v&=\mu_m(\pi^{\star})\wedge\mu_e(r_{\pi^{\star}}),\\
\mathrm{out}(v)&=
\begin{cases}
r_{\pi^{\star}}, & v=1,\\[1pt]
\bot\ \text{(next plan)}, & v=0,
\end{cases}
\end{aligned}
\end{equation}
where the second branch consumes one unit of $\mathcal{B}$ and returns to
Eq.~\eqref{eq:select}. Every released result carries a trace
\begin{equation}
\label{eq:trace}
\rho=\big(t,\ \pi^{\star},\ \theta,\ v,\ h(\Pi_\tau),\ h(\Phi_\sigma)\big),
\end{equation}
so a report is the pair $\big(M_{\mathrm{test}}(\pi^{\star}),\rho\big)$: the number and the
record that produced it.

Selection happens inside the knowledge-defined space. The Analyst reads the task card and
the candidate space, and may only select a plan id and fill parameters within
\texttt{prior\_range}; it cannot add primitives, write numerical routines, or revise a
choice after seeing evaluation results. The selection is frozen before evaluation, together
with the split and the budget, and recorded in the run metadata. Appendix~\ref{app:plans} lists, for each dataset, the final plan: feature extraction,
additional processing and classifier (Table~\ref{tab:f}).

\subsection{Evolution: Human--Agent Collaboration and Long-Horizon Exploration}
\label{sec:evolution}

The system comes to work and improve autonomously through rule-constrained control, in three
phases: design, where the human fixes the project-level rules (PRules); collaboration, where
humans and agents accumulate experience on concrete tasks; and long-horizon exploration, where
the agents explore new tasks on their own (Appendix~\ref{app:evolution}; Figure~\ref{fig:stages} in
Appendix~\ref{app:extra-figs}).

\section{Experimental Setup and Analysis}
\label{sec:setup}

This section reports datasets and metrics, main results, cost and scale, qualitative observations, and the two ablations.

\subsection{Data Preprocessing and Experimental Environment}
\label{sec:datasets}

\begin{figure}[t]
  \centering
  \includegraphics[width=0.95\linewidth]{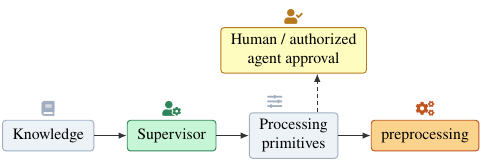}
  \caption{Preprocessing primitives: knowledge passes through the Supervisor, which drafts the
  primitives, and the human or an authorized agent approves them; the frozen primitives are
  then only called by the preprocessing step.}
  \label{fig:preproc}
\end{figure}

Before entering the candidate space, the raw data pass through a set of deterministic
preprocessing primitives that are separated from method selection and are read-only for the
agents. The Supervisor drafts them, the human or an authorized agent approves them, and the
analysis pipeline then only calls the frozen versions. Appendix~\ref{app:preproc} gives the
primitives, the freezing procedure and the audit that checks the applied preprocessing against
the frozen record (Figure~\ref{fig:preproc}).

We use nine public EEG datasets covering abnormality detection, event classification, emotion recognition, disease discrimination, motor imagery, workload, and sleep staging: TUAB for binary abnormality detection~\cite{obeid2016tuh}, TUEV for six-class event recognition~\cite{obeid2016tuh}, SEED for three-class emotion recognition~\cite{zheng2017seed}, TDBrain for binary resting-state classification~\cite{vandijk2022tdbrain}, ADFTD for binary Alzheimer's disease versus healthy control~\cite{miltiadous2023adftd}, BCIC-IV-2a for four-class motor imagery~\cite{brunner2008bcic}, Workload for binary rest versus mental arithmetic~\cite{zyma2019mentalarithmetic}, HMC for five-class sleep staging~\cite{physionet2026hmc}, and TUSL for three-class background/slow-wave/seizure classification~\cite{vonweltin2018slowing}. The data scale of each dataset and the split actually used are given in Appendix~\ref{app:dataset-scale} (Tables~\ref{tab:scale} and~\ref{tab:split}). Workload denotes the Zyma mental-arithmetic dataset; the radar figures keep the dataset's original short name. Per-dataset reported pools, preprocessing and splits are given in Table~\ref{tab:datasets} .

All experiments are orchestrated by the DeepSeek Harness (DSH), whose \texttt{analagent} plugin owns the run contract, the role sessions and the per-run records; all five roles call the DeepSeek API model \texttt{deepseek-flash} (DeepSeek-V4.1-Flash) with the same temperature, tool set, context setting and no budget cap, so that the only difference between roles is the prompt. The exact versions, the numeric stack and the hardware are given in Appendix~\ref{app:env}.

\subsection{Evaluation Metrics}
\label{sec:metrics}

\begin{table}[t]
\centering
\scriptsize
\setlength{\tabcolsep}{2.5pt}
\renewcommand{\arraystretch}{0.82}
\caption{Experiments on the nine datasets. Balanced accuracy (higher is better); \textbf{bold}
marks the best value in each column. Baseline
numbers are quoted from the original papers as our reproductions gave lower scores;
see~\cite{liu2026eegfmcompass} for a detailed analysis.}
\label{tab_r1}
\begin{tabular}{@{}lccc@{\hspace{0.6em}}ccc@{\hspace{0.6em}}ccc@{}}
\toprule
Method & TUAB & TUEV & SEED & TDBrain & ADFTD & BCIC-IV-2a & Workload & HMC & TUSL \\
       & (2) & (6) & (3) & (2) & (2) & (4) & (2) & (5) & (3) \\
\midrule
\multicolumn{10}{@{}l}{\emph{Task-specific, trained from scratch (single-task)}} \\
SPaRCNet~\cite{jing2023sparcnet} & 0.775 & 0.431 & 0.574 & 0.747 & 0.713 & 0.470 & 0.613 & 0.554 & 0.569 \\
EEGNet~\cite{lawhern2018eegnet} & 0.771 & 0.398 & 0.625 & 0.752 & 0.743 & 0.446 & 0.609 & 0.622 & 0.574 \\
CNN-Transformer & 0.782 & 0.419 & 0.616 & 0.781 & 0.679 & 0.458 & 0.591 & 0.642 & 0.556 \\
EEGConformer~\cite{song2023eegconformer} & 0.775 & 0.413 & 0.674 & 0.792 & 0.739 & 0.468 & 0.659 & 0.698 & 0.597 \\
FFCL~\cite{li2022ffcl} & 0.779 & 0.400 & 0.578 & 0.790 & 0.706 & 0.451 & 0.673 & 0.637 & 0.588 \\
ST-Transformer~\cite{song2021sttransformer} & 0.793 & 0.396 & 0.564 & 0.774 & 0.750 & 0.452 & 0.604 & 0.595 & 0.493 \\
ContraWR~\cite{yang2023contrawr} & 0.775 & 0.436 & 0.603 & 0.802 & 0.721 & 0.468 & 0.675 & 0.616 & 0.583 \\
\midrule
\multicolumn{10}{@{}l}{\emph{Pretrained only, frozen linear probe (multi-task pretraining)}} \\
NeuroLM-XL~\cite{jiang2025neurolm} & 0.797 & 0.468 & 0.603 & 0.763 & 0.675 & 0.519 & 0.634 & 0.576 & 0.684 \\
EEGPT~\cite{wang2024eegpt} & 0.792 & 0.623 & 0.712 & 0.819 & 0.653 & 0.528 & 0.630 & 0.703 & 0.729 \\
Uni-NTFM (linear probe)~\cite{chen2026unintfm} & 0.784 & 0.624 & 0.703 & 0.825 & 0.681 & 0.526 & 0.638 & 0.716 & 0.731 \\
\midrule
\multicolumn{10}{@{}l}{\emph{Pretrained then fine-tuned on one dataset (single-task)}} \\
BIOT~\cite{yang2023biot} & 0.796 & 0.528 & 0.710 & 0.807 & 0.776 & 0.475 & 0.665 & 0.686 & 0.576 \\
LaBraM~\cite{jiang2024labram} & 0.814 & 0.641 & 0.732 & 0.812 & 0.749 & 0.560 & 0.661 & 0.729 & 0.762 \\
CBraMod~\cite{wang2025cbramod} & 0.789 & 0.667 & 0.727 & 0.828 & 0.764 & 0.514 & 0.654 & 0.727 & 0.739 \\
CSBrain~\cite{zhou2025csbrain} & 0.817 & 0.690 & 0.730 & -- & -- & 0.566 & -- & 0.735 & \textbf{0.857} \\
REVE~\cite{elouahidi2025reve} & 0.832 & 0.676 & -- & -- & -- & \textbf{0.640} & -- & \textbf{0.740} & -- \\
Uni-NTFM (fine-tune)~\cite{chen2026unintfm} & 0.820 & \textbf{0.699} & 0.734 & 0.837 & 0.766 & 0.561 & 0.664 & 0.731 & 0.784 \\
\midrule
\multicolumn{10}{@{}l}{\emph{Ours (no pretraining)}} \\
\textbf{Ours} & \textbf{0.846} & 0.674 & \textbf{0.791} & \textbf{0.850} & \textbf{0.810} & 0.585 & \textbf{0.769} & 0.733 & 0.762 \\
\bottomrule
\end{tabular}
\end{table}

\begin{origtable}[t]
\centering
\footnotesize
\setlength{\tabcolsep}{2pt}
\renewcommand{\arraystretch}{0.9}
\caption{Comparison with UBM-Base~\cite{banville2026ubm} on the four datasets that were not used in its
pretraining; the other five were used in pretraining and are excluded. Balanced accuracy
(higher is better); \textbf{bold} marks the better value in each column. UBM-Base is fully
fine-tuned by us from the public checkpoint.}
\label{tab:ubm}
\begin{tabular}{@{}lcccc@{}}
\toprule
Method & Workload & SEED & TUEV & TUAB \\
\midrule
UBM-Base & 0.645 & 0.650 & \textbf{0.694} & 0.845 \\
\textbf{Ours} & \textbf{0.769} & \textbf{0.791} & 0.674 & \textbf{0.846} \\
\bottomrule
\end{tabular}
\end{origtable}

We report balanced accuracy (BA, the mean of per-class recall, chance level $1/K$~\cite{grandini2020metrics}),
Cohen's $\kappa$~\cite{viera2005kappa}, macro-F1, AUC, ECE, and a 95\% cluster-bootstrap interval for BA
(2{,}000 resamples over patients/subjects; datasets with fewer than 10 test clusters, BCIC-IV-2a and
Workload, get no interval~\cite{efron1979bootstrap}). Per-class recall is also reported as its minimum and
maximum, with the majority-class fraction $\max_i n_i/n$ as baseline. For binary tasks AUC is ROC AUC and
for multi-class tasks the macro average of one-vs-rest ROC AUCs~\cite{hanley1982roc}; ECE is computed
over $B=15$ equal-width confidence bins of the top-label prediction~\cite{guo2017calibration}. Formal
definitions of all metrics are given in Appendix~\ref{app:metric-defs}.

\subsection{Quantitative Analysis}
\label{sec:quant}

\subsubsection{Comparison Experiments}
\label{sec:comparison}

Table~\ref{tab_r1} reports the nine tasks. The table has four blocks: task-specific training from scratch,
frozen linear probes from pretrained models, fine-tuning on a single dataset, and ours without
pretraining.

We rank first on TUAB (0.846, +0.015 over REVE), SEED (0.791, +0.057 over Uni-NTFM),
TDBrain (0.850, +0.013 over Uni-NTFM), ADFTD (0.810, +0.034 over BIOT) and Workload (0.769,
+0.094 over ContraWR); second on BCIC-IV-2a (0.585, behind REVE 0.640); third on HMC (0.733,
behind REVE 0.740 and CSBrain 0.734) and on TUSL (0.763, behind CSBrain 0.857 and Uni-NTFM 0.784);
and fourth on TUEV (0.674, behind Uni-NTFM 0.699, CSBrain 0.690 and REVE 0.676). Overall we rank
first on five tasks, in the top two on six and in the top three on eight, with no rank worse
than fourth: the lead exceeds three points on SEED, ADFTD and Workload and is 1.3--1.5 points
on TUAB and TDBrain, while the deficits are largest on TUSL ($-9.5$ pp) and BCIC-IV-2a
($-5.5$ pp). The method is therefore competitive overall without leading on every task.

Table~\ref{tab:ubm} reports full fine-tuning of UBM-Base on the four datasets not used in its
pretraining. It trails our pretraining-free pipeline on Workload (+12.4 pp), SEED (+14.1 pp) and
TUAB (+0.1 pp), and is higher on TUEV (-2.0 pp).

\subsubsection{Detailed Analysis of the Method}
\label{sec:metrics-detail}

Table~\ref{tab:metrics} gives the full metric set (balanced accuracy with its 95\%
cluster-bootstrap interval, Cohen's $\kappa$, macro-F1, the per-class recall range, the
majority-class fraction, AUC and ECE). The picture is consistent across the nine tasks: $\kappa$ ranges from 0.447
(BCIC-IV-2a) to 0.705 (TDBrain) and macro-F1 from 0.562 (TUEV) to 0.853 (TDBrain), the widest
per-class recall range is on HMC (0.417--0.884, whose minimum 0.417 is the lowest of the nine) and
the narrowest on Workload (0.759--0.779). AUC lies between 0.818 (BCIC-IV-2a) and 0.928 (HMC), and
ECE between 0.031 (TUEV) and 0.184 (BCIC-IV-2a): the two weakest tasks are also the least
calibrated ones, consistent with their strongly heterogeneous classes. The 95\% interval width
ranges from 0.027 on TUAB ([0.832, 0.859]) to 0.188 on ADFTD ([0.713, 0.902]), i.e.\ the
between-subject variance, not the point estimate, dominates on the clinical datasets.

\begin{table}[t]
\centering
\caption{Classification metrics for the nine reported results; protocols and evaluation
units are given in Table~\ref{tab:datasets}. BA is balanced accuracy with a 95\%
cluster-bootstrap CI, $\kappa$ Cohen's kappa, AUC ROC AUC (one-vs-rest macro for
multi-class) and ECE top-label calibration error with 15 bins. A dash marks a value not
reported: BCIC-IV-2a and Workload have fewer than 10 test clusters (no bootstrap), and TUSL
has no calibrated probabilities (ECE unavailable; AUC a SVC decision-score estimate).}
\label{tab:metrics}
\footnotesize
\setlength{\tabcolsep}{3pt}
\begin{tabular}{@{}l r l c c l c c c@{}}
\toprule
Dataset & $n$ & BA [95\% CI] & $\kappa$ & macro-F1 & Recall range & Majority & AUC & ECE \\
\midrule
TUAB & 2,990 & 0.8461 [0.8320, 0.8590] & 0.6935 & 0.8461 & 0.778--0.914 & 0.509 & 0.9176 & 0.0357 \\
TUEV & 112,237 & 0.6737 [0.6226, 0.7139] & 0.5920 & 0.5618 & 0.469--0.896 & 0.654 & 0.9115 & 0.0307 \\
SEED & 675 & 0.7911 [0.7585, 0.8252] & 0.6867 & 0.7921 & 0.724--0.889 & 0.333 & 0.9251 & 0.1284 \\
TDBrain & 147 & 0.8498 [0.7897, 0.9092] & 0.7050 & 0.8525 & 0.796--0.903 & 0.633 & 0.8951 & 0.1039 \\
ADFTD & 65 & 0.8099 [0.7133, 0.9016] & 0.6239 & 0.8118 & 0.759--0.861 & 0.554 & 0.8841 & 0.1432 \\
BCIC-IV-2a & 1,152 & 0.5851 [--] & 0.4468 & 0.5850 & 0.469--0.681 & 0.250 & 0.8177 & 0.1838 \\
Workload & 290 & 0.7690 [--] & 0.5379 & 0.7689 & 0.759--0.779 & 0.500 & 0.8522 & 0.1205 \\
HMC & 23,871 & 0.7334 [0.7055, 0.7602] & 0.6645 & 0.7204 & 0.417--0.884 & 0.370 & 0.9278 & 0.0356 \\
TUSL & 299 & 0.7625 [0.6755, 0.8261] & 0.6438 & 0.7594 & 0.640--0.890 & 0.334 & 0.8714$^{*}$ & -- \\
\bottomrule
\end{tabular}
\end{table}

\begin{figure*}[t]
  \centering
  \includegraphics[width=0.80\linewidth]{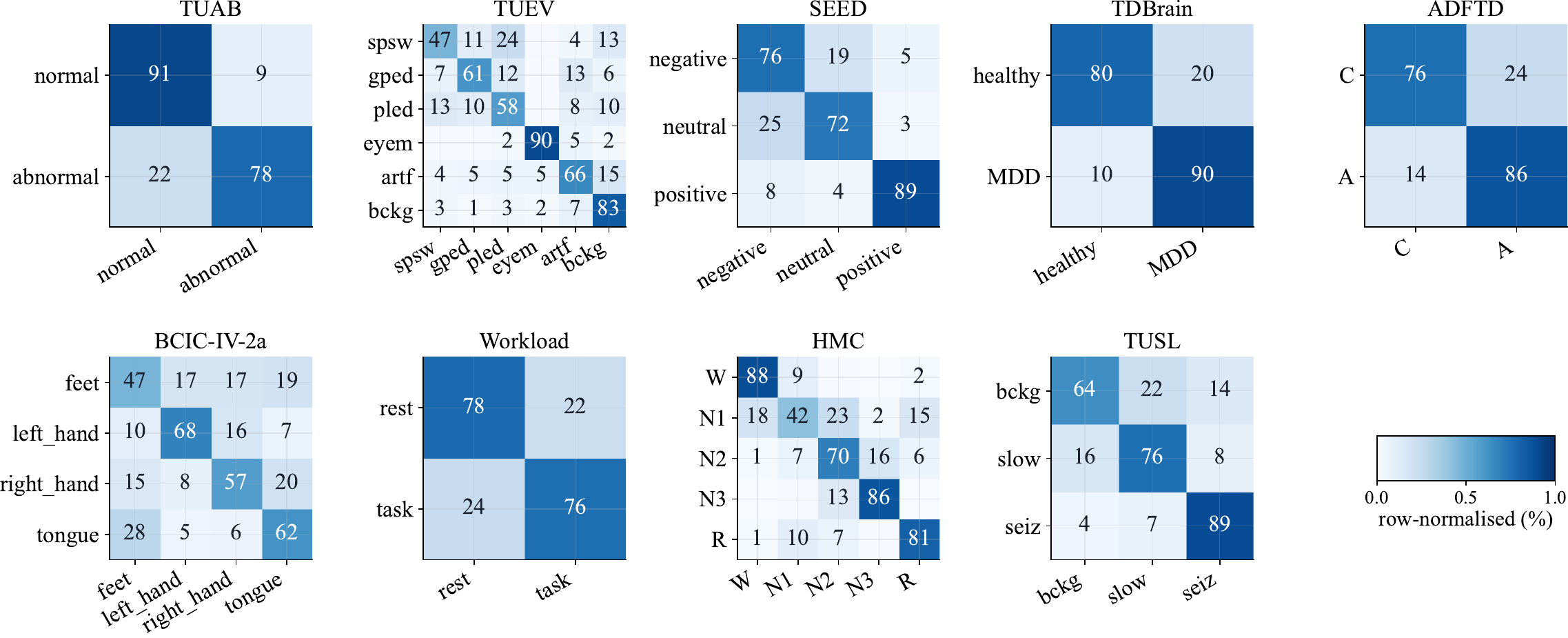}
  \caption{Row-normalised confusion matrices for the nine reported results (rows: true class,
  columns: predicted class).}
  \label{fig:confusion}
\end{figure*}

\begin{figure*}[t]
  \centering
  \includegraphics[width=0.65\linewidth]{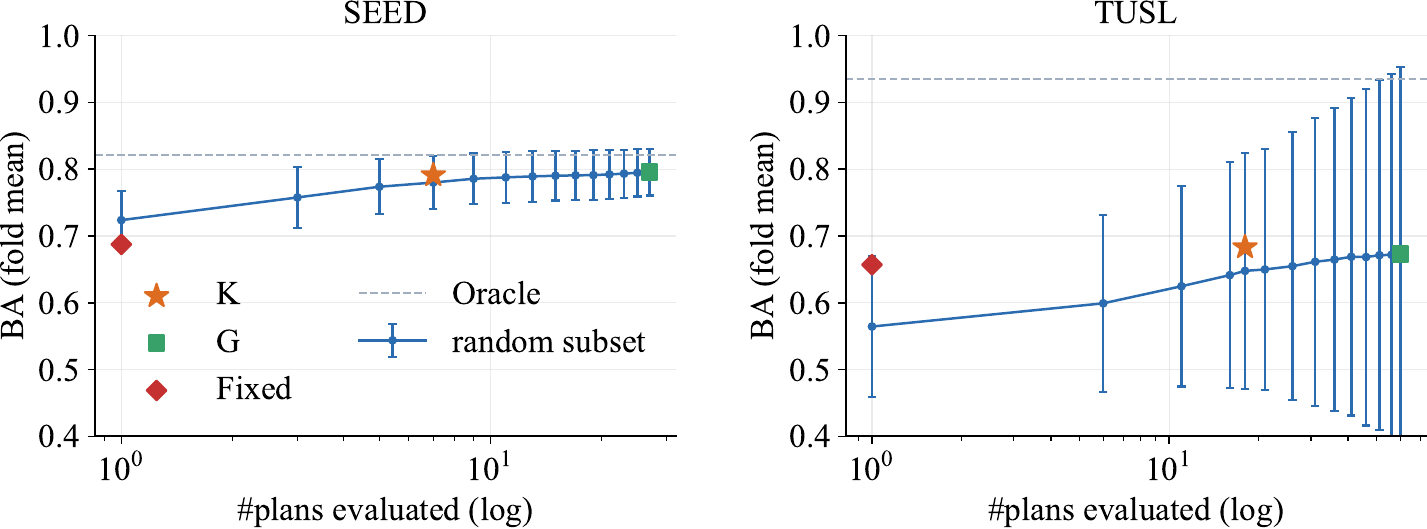}
  \caption{Knowledge-constrained cost--accuracy: fold-mean BA against the number of evaluated
  plans (log scale). Stars mark K, squares G, diamonds Fixed, the dashed line the Oracle upper
  bound; TUSL folds contain only 1--46 segments.}
  \label{fig:ablation-cost}
\end{figure*}

\subsection{Cost and Scale}
\label{sec:cost}

We do not perform representation pretraining. The linear arm (LDA/logreg, six datasets: SEED, TDBrain, ADFTD, Workload, BCIC, and TUEV) uses 382--3,992 fitted parameters, and the tree-ensemble arm (HGB, TUAB; HMC uses an equal-weight HGB$\oplus$logreg ensemble) uses $2.2\times10^{4}$--$1.1\times10^{5}$ nodes; the remaining task (TUSL) uses an RBF-SVM ($C{=}3$) on eight bipolar derivations of its 19 channels, excluded from the range because its size is set by its support vectors. The two arms count different units (parameters versus nodes), so neither is comparable with a neural network's parameter count; the feature extractors have no learned parameters. For reference, pretrained foundation models have $10^{6}$--$10^{9}$ parameters.

Our smallest linear model (ADFTD, 382 parameters) is about one eighth of EEGNet (about
$3\times10^{3}$); both arms sit below task-specific models such as EEGConformer (0.55M) and
one to four orders of magnitude below pretrained models ($3.2$M--$1.9$B).
Figure~\ref{fig:params} plots the two units separately.

\begin{figure*}[t]
  \centering
  \includegraphics[width=\linewidth]{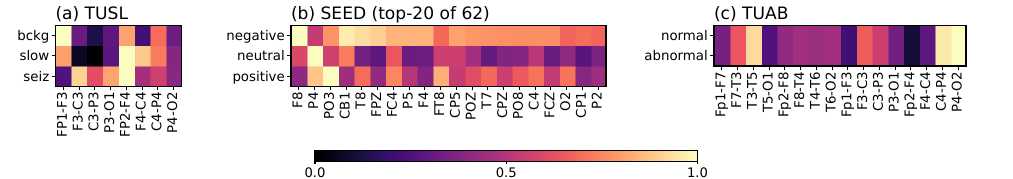}
  \caption{Channel importance of the final Ours models; per-class normalisation, lighter is
  more important; rows are classes and columns are channels. (a) TUSL: pair-block permutation importance (recall drop of the true class),
  8 bipolar pairs. (b) SEED: mean LDA $|\beta|$ over five folds, summed over five bands; the
  top 20 of 62 channels by maximum importance are shown (CB1/CB2 positions approximate).
  (c) TUAB: channel-group permutation importance over 16 bipolar pairs; the normal and abnormal
  rows are identical. These are model attributions, not causal or clinical
  evidence; values are not comparable across tasks.}
  \label{fig:heatmap}
\end{figure*}

\begin{figure*}[t]
  \centering
  \includegraphics[width=\linewidth]{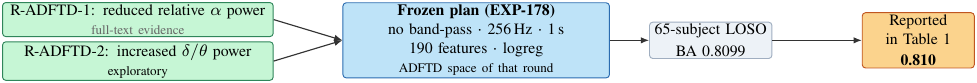}
  \caption{From rule entries to the reported number: trace of the ADFTD \texttt{0.810}
  (run EXP-178). R-ADFTD-1 (reduced relative alpha power, full-text evidence) and R-ADFTD-2
  (increased delta/theta, exploratory) map to the frozen plan (no band-pass; 256\,Hz, 1\,s;
  190 features; logreg); the 65-subject LOSO evaluation gives BA 0.8099, reported as 0.810 in
  Table~\ref{tab_r1}. Every item is recorded in the run directory (\texttt{adftd\_spatial.json}, \texttt{adftd\_ci.json}, \texttt{run.log}; Table~\ref{tab:trace}).}
  \label{fig:trace}
\end{figure*}

\begin{figure}[t]
  \centering
  \includegraphics[width=0.98\linewidth]{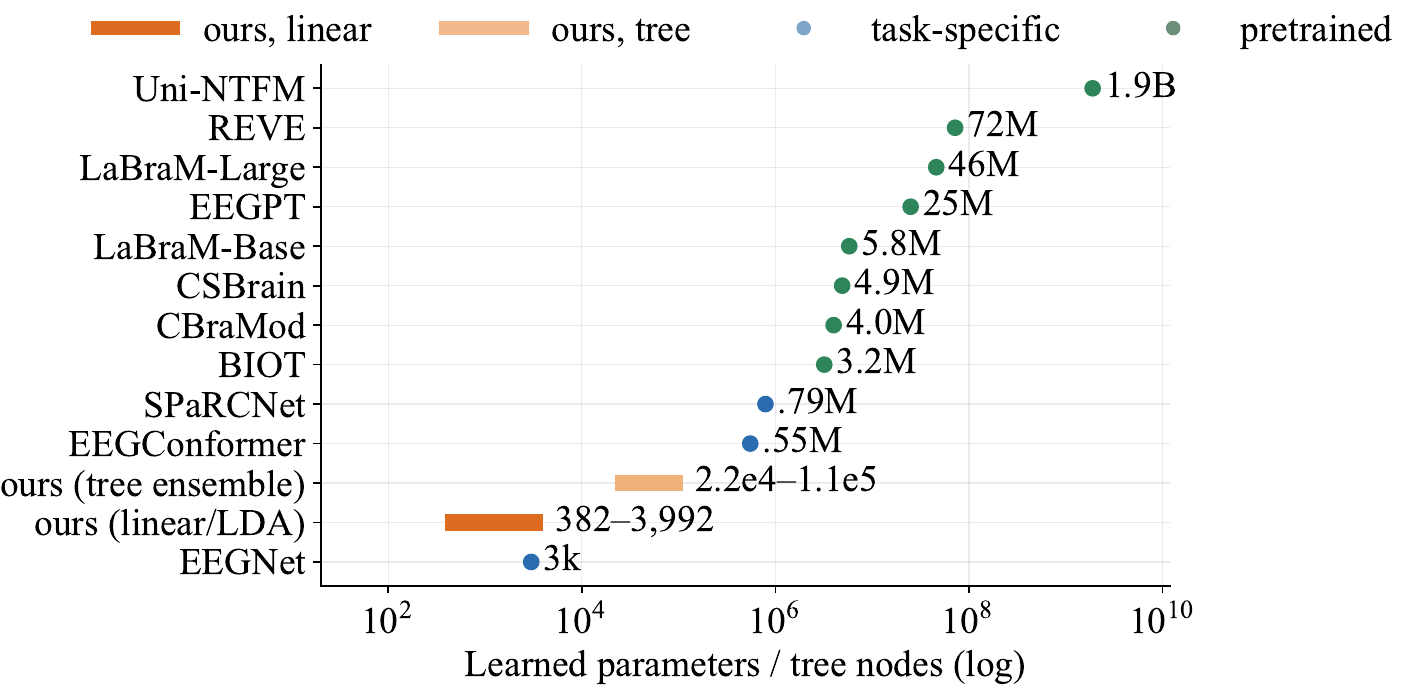}
  \caption{Parameter/node scale on a logarithmic axis: orange marks the linear/LDA arm (fitted
  parameters), light orange marks the tree-ensemble arm (node count), and the remaining entries
  are external models.}
  \label{fig:params}
\end{figure}

A full training and evaluation run on a single CPU takes 10.5 s (Workload) to 279.7 s (TUEV) from cached features, and the heaviest plan selection peaks at 8.7 GB; for reference, the pretraining routes report hundreds of GPU hours (about 480 A5000 h for CBraMod, 404 A100 h for CSBrain and 260 A100 h for REVE).

\subsection{Qualitative Analysis}
\label{sec:qual}

\subsubsection{Rules as Executable Hypotheses}
\label{sec:rules}

The method rules are testable objects: every behaviour traces to a content entry, and rule
auditing combines theoretical comparison with empirical checks that can overturn a rule.
Appendix~\ref{app:rule-audit} shows how a standard ADFTD band-pass rule was overturned.

\subsubsection{Traceability of a Result}
\label{sec:trace}

Figure~\ref{fig:trace} traces the ADFTD \texttt{0.810} from its rule entries to the run
records; Table~\ref{tab:trace} (Appendix~\ref{app:trace}) lists the chain item by item.

\subsubsection{Channel Attribution of the Selected Models}
\label{sec:attribution}

Figure~\ref{fig:heatmap} attributes the final Ours model of three tasks to channels. On TUSL the background class leans on the left fronto-central
pair FP1--F3 (1.00), the slow class on the right pairs FP2--F4 (1.00) and F4--C4 (0.88), and
the seizure class on F3--C3 (0.91) and P3--O1 (0.81); C3--P3 is silent for background
(0.13) and slow (0.00) yet 0.61 for seizure. On SEED negative peaks on right
temporal/frontal channels (F8 1.00, CB1 0.96, T8 0.93, FPZ 0.90),
neutral on P4 (1.00) with CB1 (0.73) and FC4 (0.64), and positive on posterior channels
(PO3 1.00, P4 0.88, O2 0.71) ; FC4 is the only channel in the top six of all
three classes, while F7, F3 and F5 stay below 0.25. On TUAB the binary ensemble
relies mainly on posterior and temporal pairs (P4--O2 1.00, C4--P4 0.96, T3--T5 0.92) and
least on Fp2--F4 (0.10); its normal and abnormal rows coincide, so this is
one class-agnostic pattern. No channel or pair dominates all three tasks. These are
post-hoc attributions, not causal or clinical evidence.

\subsection{Ablation Analysis}
\label{sec:ablation}
\label{sec:ablation-knowledge}

To separate ``knowledge-constrained per-task selection'' from ``picking an arbitrary plan,'' we ablate on SEED (five subject-grouped folds, 675 clips) and TUSL (LOSO over 38 patients,
299 segments), selecting only on three inner folds of the training set and scoring on the
outer test set; all arms share preprocessing and split.

K is the knowledge space (SEED: 7 normalisation/aggregation variants; TUSL: 18 plans over
all-band and five single bands times SVM, LDA and logreg), G the generic space (SEED: 27;
TUSL: 60, adding covariance/tangent, HGB, ExtraTrees and more hyperparameters), Fixed one
generic plan (all-band + logreg), and Oracle the best plan
on the fold's test set (upper bound).

Table~\ref{tab:ablation} reports the OOF results for K/G/Fixed. A fixed generic plan is clearly worse: on SEED it is 10.4 pp below K (paired 95\% CI [5.2, 15.6] pp) and on TUSL 6.6 pp lower. The gain therefore comes from choosing a plan per task, not from one fixed plan.

\begin{center}
  \captionof{table}{Ablation of knowledge-constrained per-task selection (OOF). K: knowledge
  space; G: generic space; Fixed: one fixed generic plan.}
  \label{tab:ablation}
  \footnotesize
  \renewcommand{\arraystretch}{0.88}
  \setlength{\tabcolsep}{3pt}
  \begin{tabular}{@{}llccc@{}}
    \toprule
    Dataset & Arm & BA & F1 & $\kappa$ \tabularnewline
    \midrule
    SEED & K & 0.7911 & 0.7921 & 0.6867 \tabularnewline
         & G & 0.7956 & 0.7956 & 0.6933 \tabularnewline
         & Fixed & 0.6874 & 0.6885 & 0.5311 \tabularnewline
    \midrule
    TUSL & K & 0.7622 & 0.7519 & 0.6177 \tabularnewline
         & G & 0.7116 & 0.6908 & 0.5394 \tabularnewline
         & Fixed & 0.6965 & 0.6893 & 0.5200 \tabularnewline
    \bottomrule
  \end{tabular}
\end{center}

K and the larger G are not significantly different: on SEED K is 0.4 pp lower (0.791 vs 0.796; CI [-3.1, +2.1] pp), and on TUSL the fold mean is 1.0 pp higher (0.683 vs 0.673; CI [-1.1, +3.6] pp); K evaluates only 7/27 and 18/60 plans. The cost--accuracy curves (Figure~\ref{fig:ablation-cost}) show that at the same budget K is above random subsets (by 1.1 pp at 7 plans on SEED and 3.6 pp at 18 plans on TUSL), and that the curve is essentially flat after K: the extra plans in G bring little marginal gain.

On TUSL K is 5.05 pp above G in OOF, but the gap comes almost entirely from one 46-segment fold: removing it makes K $\approx$ G, since G sometimes picks ExtraTrees/LDA whose inner-CV score is high but whose test performance collapses. We therefore call K ``cheaper and more stable at the same budget'' rather than ``K $>$ G''. Selection reliability and calibration are detailed in Appendix~\ref{app:ablation-details}.

\subsection{Audit Ablation}
\label{sec:audit-findings}

\begin{figure}[t]
  \centering
  \includegraphics[width=0.90\linewidth]{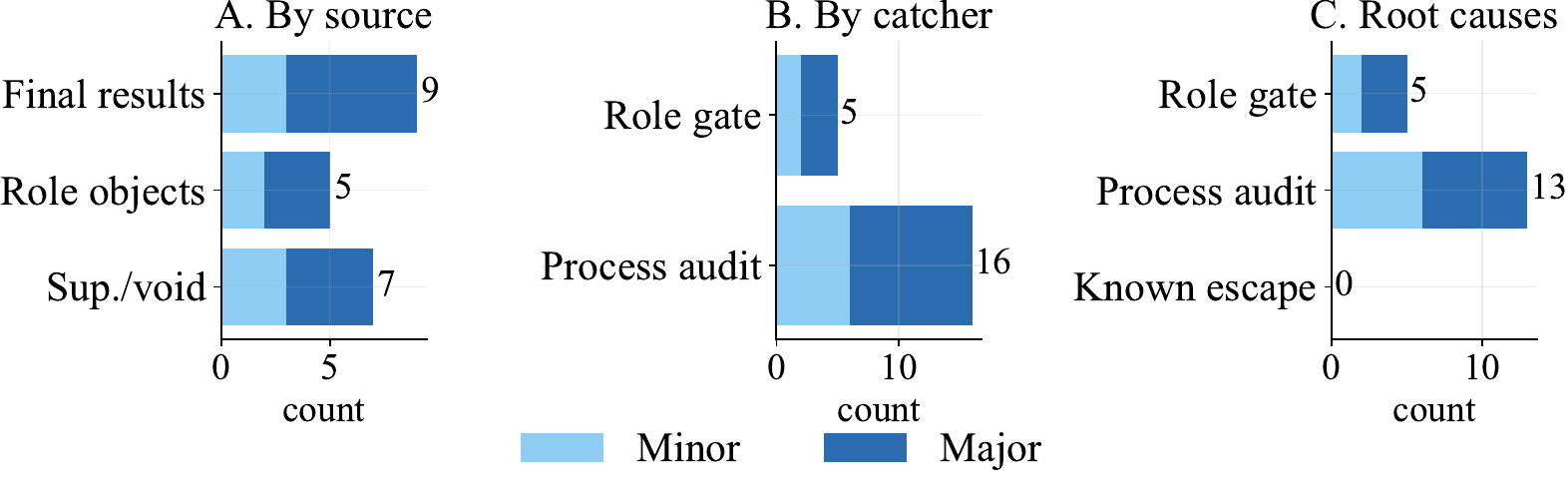}
  \caption{Audit findings and interception. A: 21 error events by source and severity; B: by
  catcher and severity; C: 18 independent root causes by catcher (zero known escapes).}
  \label{fig:audit-errors}
\end{figure}

We ablate the audit. The Supervisor's process audit is part of the last step of result release, and the auditors' in-loop Vote:AND gate is the step before it. They catch different failures: the process audit recorded 13 of the 18 independent root causes (7 major), the gate 5 (3 major). Without the process audit, the release step would return 13/18 (72.2\%) undetected; the gate alone catches 5/18. All nine final results had a finding before the audit (six major), so the nine numbers would have shipped defective. Without the gate, its five root causes (three major) would not be blocked at release. Together they intercept 18/18 with zero known escapes (Figure~\ref{fig:audit-errors}, Table~\ref{tab:audit-ablation}); the process audit is part of the release condition.

\section{Conclusion}
\label{sec:conclusion}

We have proposed and run EEG-Council, a Supervisor--Coordinator--Analyst team with two auditors
that turns human-written knowledge into testable hypotheses and rules, maps them to a finite
candidate space, and completes the end-to-end pipeline from data reading to analysis under frozen
preprocessing and splits. Every run records its rules, split, metrics and approval, so results are
traceable item by item; approval can be automatic or human, who retains responsibility, and the
agents explore new tasks on their own.

Three directions remain open: scale-out and parallel scheduling are unvalidated; the rule library
covers only EEG literature, so a task without prior knowledge falls back to search; and automatic
approval reduces the per-run burden, but project-level rules and responsibility remain with
humans.

\section*{Impact Statement}
EEG-Council aims to make EEG analysis more reproducible, auditable and affordable: it replaces
ad-hoc manual pipelines with a rule-governed, frozen and fully traced workflow that runs on a
single CPU. The main potential benefits are therefore lower computational and personnel cost and
a reusable, verifiable record for under-resourced research groups. The work also carries risks.
EEG recordings and their derived features are sensitive health data; although all experiments
here use public datasets, real deployments must comply with local privacy and consent rules.
Automated analyses may be over-trusted or misused as clinical decision tools: EEG-Council is a
research prototype, not a medical device, and the architecture keeps a human in the loop through
the Supervisor interface, two independent audits and a final Vote:AND release gate. We further
report per-dataset results with confidence intervals, since the nine public corpora differ in
subjects, hardware and labels and our conclusions are bounded by them.

\section*{AI Disclosure Statement}
Generative AI tools were used in preparing this submission. (i) A generative image model produced
the cartoon robot avatars and the clinician--subject illustration that appear as decorative
visual elements in Figure~1; these illustrations contain no experimental data.
(ii) A large-language-model assistant was used to polish the text and to proofread spelling and
typesetting errors. All AI-assisted outputs were reviewed, verified and edited by the authors,
who checked the text, equations, citations and figures for correctness and take full
responsibility for the content of the paper. Generative AI was not used to generate research
ideas, experimental data, or results.


\bibliographystyle{icml2027}
\bibliography{bib/refs}
\newpage
\appendix
\onecolumn
\raggedbottom
\let\table\origtable
\let\endtable\endorigtable
\section{Extended Related Work}
\label{app:rw}

This appendix expands Section~\ref{sec:rw}. It reviews pretrained foundation models for EEG,
work that uses language-model agents for EEG analysis, and the debate between knowledge
sources and data fitting, work by work.

\subsection{Pretrained Foundation Models for EEG}
\label{app:rw-foundation}

LaBraM learns a general representation by masked modelling on large EEG corpora~\cite{jiang2024labram}: it splits continuous EEG into patches, predicts discretised quantisation targets, and transfers the representation to multiple downstream tasks. BIOT proposes a cross-dataset, cross-channel biosignal Transformer~\cite{yang2023biot}; channel tokenisation handles inconsistent montages, so one model can be transferred across acquisition configurations. EEGPT proposes a dual self-supervised pretraining framework~\cite{wang2024eegpt}, and its learned representation can be used downstream with a frozen linear probe. CBraMod proposes a criss-cross spatiotemporal backbone~\cite{wang2025cbramod}, reconstructs masked input through spatial and temporal branches, has about 4M parameters, and is pretrained on roughly 9,000 hours of EEG. CSBrain proposes cross-scale spatiotemporal modelling~\cite{zhou2025csbrain}, combining multi-scale receptive fields across convolutions and attention. REVE is pretrained on about 25,000 subjects and roughly 61,000 hours of EEG and adapts to arbitrary channel layouts~\cite{elouahidi2025reve}. NeuroLM takes a language model as the backbone~\cite{jiang2025neurolm}: it first discretises EEG into tokens and then performs multi-task instruction tuning on about 25,000 hours of data. Uni-NTFM proposes a unified multi-task foundation model~\cite{chen2026unintfm}, pretrained on about 28,000 hours of EEG and evaluated with both linear probes and fine-tuning on nine downstream datasets. On the classical side, CSP~\cite{blankertz2008optimizing}, FBCSP~\cite{ang2008fbcsp}, and covariance-based Riemannian tangent-space methods~\cite{congedo2017riemannian} provide reproducible baselines, and MOABB~\cite{chevallier2024moabb} standardises these pipelines.

Among lightweight convolutional networks that do not require pretraining, EEGNet~\cite{lawhern2018eegnet} and ShallowConvNet~\cite{schirrmeister2017eegcnn} are common comparison baselines.

Classical pipelines (CSP~\cite{blankertz2008optimizing}, FBCSP~\cite{ang2008fbcsp}, the Riemannian
tangent space~\cite{congedo2017riemannian}, standardised by MOABB~\cite{chevallier2024moabb})
and lightweight convolutional networks (EEGNet~\cite{lawhern2018eegnet},
ShallowConvNet~\cite{schirrmeister2017eegcnn}) provide the reproducible baselines we compare
against.

These pretrained foundation models depend on thousands to tens of thousands of hours of data and on multi-GPU pretraining (for example, about 9,000 hours for CBraMod and about 28,000 hours for Uni-NTFM). We do not pretrain a deep model; the whole procedure runs on a single CPU, and the heaviest task has a single-fold peak memory of 8.7 GB. Detailed cost and performance comparisons are given in the experimental section.

More recent large-scale models push the scale further: the Universal Brain Model (UBM)~\cite{banville2026ubm}
unifies five brain-recording modalities in one encoder, and OmniEEG~\cite{omniintel2026omnieeg}
maps arbitrary electrode montages onto a brain atlas; we evaluate their public UBM-Base and
OmniEEG-0.1-Large checkpoints in Table~\ref{tab_r1}.

\subsection{Language-Model Agents for EEG Analysis}
\label{app:rw-agents}

EEGAgent proposes a unified automated EEG analysis framework~\cite{zhao2026eegagent}, chaining preprocessing, features, model selection, and reporting into callable tools. Agentic EEG Pipeline Synthesis proposes MCP-based pipeline synthesis~\cite{higashionna2026agentic}, in which a language model retrieves and orchestrates analysis steps on tool servers. NeuroWeaver proposes evolutionary EEG pipeline search~\cite{wang2026neuroweaver}, in which an agent generates, evaluates, and iterates candidate pipelines. AutoMI proposes multi-agent, hands-free motor-imagery classification~\cite{zhao2026automi}, delegating modelling and tuning to a language-model team. EEG-AI proposes agent-assisted semi-automated preprocessing~\cite{abdou2026eegai}, delegating artefact identification and parameter selection to a model.

Among these works, EEG-AI only performs preprocessing, the MCP work only orchestrates preprocessing and makes zero-shot judgements, and AutoMI targets a single motor-imagery task; their task coverage is relatively narrow. The remaining works delegate the final decision to a scheduled deep model or to a network inside generated code (the lightweight CNN of NeuroWeaver, the off-the-shelf task models of EEGAgent). In contrast, our agents learn from human knowledge and design the analysis plan itself, so the method covers a broader set of tasks without deep-model intervention. Performance comparisons are given in the experimental section.

Agentic EEG pipelines automate parts of this analysis. EEGAgent~\cite{zhao2026eegagent}
chains preprocessing, features, model selection and reporting into callable tools; Agentic EEG
Pipeline Synthesis~\cite{higashionna2026agentic} retrieves and orchestrates analysis steps on
tool servers; NeuroWeaver~\cite{wang2026neuroweaver} searches evolutionary pipeline variants;
AutoMI~\cite{zhao2026automi} delegates motor-imagery modelling to a model team; and
EEG-AI~\cite{abdou2026eegai} covers preprocessing only. Their task coverage is narrow, and the
final decision is delegated to a scheduled deep model or to a network inside generated code.
EEG-AI does keep a record of its preprocessing steps, but the analysis decision remains inside
the model (Figure~\ref{fig:teaser}). Our agents instead design the analysis plan from human
knowledge, so the method covers a broader set of tasks without deep-model intervention.

\subsection{Knowledge Sources versus Data Fitting}
\label{app:rw-knowledge}

Expert-Augmented Machine Learning proposes explicitly injecting expert knowledge into a machine-learning pipeline~\cite{gennatas2020eaml}: on intensive-care data it first generates rules from data and then has clinicians rate the risk of each rule's subpopulation; filtering rules by clinician--model disagreement improves out-of-sample performance and reduces the data needed. Benaroch et al.\ study when feature optimisation for motor-imagery BCI should include prior knowledge~\cite{benaroch2022prior}: they track each subject's most discriminative frequency band (MDFB) and compare a constrained algorithm (forcing the MDFB into an interval associated with high performance) with an unconstrained algorithm in an online experiment; the constrained algorithm has the best average performance, but the authors do not establish causality and further use machine learning to select an algorithm per subject. Barbaste et al.\ propose a large-scale benchmark covering more than 340,000 algorithm configurations~\cite{barbaste2025rethinking}: they combine CSP, Riemannian geometry, functional connectivity, and entropy/fractal features, and evaluate per subject on three public datasets; covariance tangent space and CSP perform best on average, but the advantage depends strongly on the dataset and inter-subject variability persists. On tabular data, Ghaffarzadeh-Esfahani et al.\ compare classical feature-based machine learning with language models~\cite{ghaffarzadeh2025llm}: on 9,134 COVID-19 patients, gradient-boosted trees reach F1 of 0.87/0.83 (internal/external validation), whereas GPT-4 zero-shot reaches 0.43. MOABB~\cite{chevallier2024moabb} standardises data splits and evaluation for classical pipelines.

These works show that human experience can improve analysis quality, but acquiring and encoding knowledge still requires experts to participate item by item (EAML needs 15 clinicians to rate rules, and Benaroch et al.\ need manually specified constraints). Our agents write knowledge as a readable library of prior rules and a candidate space, and then complete plan selection and subsequent tuning for a concrete task inside the declared space: the agents make the design and decisions, and humans only perform a small amount of review up front.

The debate above leads to the present paper. We do not try to replace knowledge with data, nor do we treat knowledge as an untestable prior. Instead, we write knowledge as rules, restrict the rules to a searchable candidate space, and test them with a frozen evaluation protocol.

A third line asks when expert knowledge helps. Expert-Augmented
ML~\cite{gennatas2020eaml} injects clinician-rated rules, Benaroch et
al.~\cite{benaroch2022prior} constrain motor-imagery feature optimisation with prior
knowledge, and Barbaste et al.~\cite{barbaste2025rethinking} benchmark 340,000 classical
configurations; on tabular data, gradient-boosted trees still beat zero-shot
GPT-4~\cite{ghaffarzadeh2025llm}. All of them require experts to participate item by item.
We write knowledge as a readable library of prior rules and a candidate space, and let the agents
make the design decisions inside that space, with humans reviewing up front.
Appendix~\ref{app:rw} gives the per-work discussion.

\section{Additional Details}
\label{app:details}

This appendix gives the per-dataset scale, preprocessing, splits and candidate spaces, the
metric figures, the execution environment, an end-to-end case, the system evolution and
observations on human--agent collaboration. Appendix~\ref{app:supp} follows with the final
plans, the dataset scale and splits, the metric definitions, the detailed metric tables, the
traceability record, the ablation table, the audit findings and the remaining figures.

\subsection{Dataset Details}
\label{app:datasets}

Table~\ref{tab:datasets} lists the reported-pool scale, preprocessing, evaluation unit and protocol, split, and chance level behind Table~\ref{tab_r1}; the final features and classifiers are given in Table~\ref{tab:f}. Filtering and resampling are frozen primitives fixed before a run starts; steps not provided by the dataset are left untouched (marked ``--'').

\begin{table}[!htbp]
\centering
\caption{Per-dataset details. Reported pool = all units actually used by the main-table number; ``incl.\ test''
marks official or reserved test units included in that pool. Final features and classifiers are given in Table~\ref{tab:f}.
``--'' means no additional step is taken.}
\label{tab:datasets}
\normalsize

\setlength{\tabcolsep}{1.8pt}
\begin{tabularx}{\linewidth}{@{}>{\raggedright\arraybackslash}p{2.45cm}>{\raggedright\arraybackslash}X>{\raggedright\arraybackslash}X>{\raggedright\arraybackslash}X>{\raggedright\arraybackslash}p{2.5cm}c@{}}
\toprule
Dataset & Scale; channels; rate & Preprocessing (filter; window; normalisation) & Unit / protocol & Split & Chance \\
\midrule
TUAB~\cite{obeid2016tuh} & 2,990 records (incl.\ 276 test; 2,328 patients); 16 bipolar; 200\,Hz & 0.1--75, notch 50; 10\,s; bp + spectral shape, 128-d & recording; full 5-fold OOF & official train/eval & 0.500 \\
TUEV~\cite{obeid2016tuh} & 112,237 windows (incl.\ 28,305 test; 370 groups); 16 bipolar; 200\,Hz & 0.1--75; 5\,s; morphology 224 + band/synchrony 166 & window; full 5-fold OOF & official train/val/eval & 0.167 \\
SEED~\cite{zheng2017seed} & 675 clips (incl.\ 4 E-test subjects); 62 ch; 200\,Hz & 1--45; 1\,s; per-subject$\times$session z (transductive) & clip; full 5-fold OOF & G-dev 11 / E-test 4 & 0.333 \\
TDBrain~\cite{vandijk2022tdbrain} & 490 subjects (147 test); 26 ch; 500\,Hz & 1--45; full record; -- & subject; 70/30 (dev, reused) & 70/30 & 0.500 \\
ADFTD~\cite{miltiadous2023adftd} & 65 subjects (36 A / 29 C); 19 ch; 256\,Hz & none (resampled to 256\,Hz); 1\,s; per-subject z $\oplus$ mean & subject; LOSO (dev) & 65-subject LOSO (A/C) & 0.500 \\
BCIC-IV-2a~\cite{brunner2008bcic} & 1,152 trials (A08--09); 22 ch; 200\,Hz & 0.3--40; 2--6\,s; EA + CORAL + self-training (transductive) & trial; test (prereg., transductive, reused) & A01--05 / A06--07 / A08--09 & 0.250 \\
Workload~\cite{zyma2019mentalarithmetic} & 290 windows (10 test files); 19 ch; 200\,Hz & 0.1--75, notch 50; 4\,s/hop 2\,s; per-subject centering (transductive) & window; test (prereg., transductive, reused) & 26/5/5 subjects & 0.500 \\
HMC~\cite{physionet2026hmc} & 23,871 epochs (26 patients); 4 ch; 256\,Hz & Welch; 30\,s; standard scaler & epoch; test once & CSBrain 100/25/26 & 0.200 \\
TUSL~\cite{vonweltin2018slowing} & 299 segments (incl.\ 105 test); 19 ch; 256\,Hz & none (native 256\,Hz); 10\,s; standard scaler & segment; full LOSO pooled & 38-patient LOSO; 6:2:2 reserved & 0.333 \\
\bottomrule
\end{tabularx}
\end{table}

Some preprocessing conditions use unlabelled target-subject data (Euclidean alignment, CORAL, self-training, or per-subject calibration); the table marks these as transductive. Numbers under such a condition should be read under that setting rather than as zero-shot results.

\subsection{Preprocessing Primitives}
\label{app:preproc}

Before entering the candidate space, the raw data pass through a set of deterministic
preprocessing primitives that are separated from method selection and are read-only for the
agents. The Supervisor proposes the primitives (channel-name normalisation table, segmentation
and windowing, band-pass, re-referencing, resampling and metric computation; implemented with
MNE-Python~\cite{gramfort2013mne}) together with their parameters and rationale, and they are
frozen only after the human or an authorized agent approves them (Figure~\ref{fig:preproc});
the Supervisor cannot commit them on its own. In team runs the Analyst calls the frozen
primitives; the same applies to runs the Supervisor executes directly. During review the
Evidence Auditor and the Method Auditor check that the preprocessing actually applied matches
the frozen rules. Data enter as a read-only copy: adapters only parse, and channel names are
matched against a frozen standard-name table without fuzzy matching. Window length and sampling
rate are fixed per task in the task card, while filtering and resampling are frozen before the
task starts; events and labels are aligned to the trial level.

\subsection{Candidate Spaces}
\label{app:spaces}

Table~\ref{tab:spaces} lists the frozen candidate space of each task. A space is frozen before the task starts (sha256 recorded); the final reported configuration is given in Table~\ref{tab:f}.

\begin{table}[!htbp]
\centering
\caption{Frozen candidate spaces for the nine tasks (\texttt{spaces/<id>.yaml}). A space is
frozen before the task starts; the final reported configuration is given in Table~\ref{tab:f}.
The frozen spaces for ADFTD and Workload are 3-class, whereas the reported tasks are 2-class
A/C and 2-class rest/task. CSP is absent for SEED because the frozen primitive only supports
$K=2$.}
\label{tab:spaces}
\normalsize

\setlength{\tabcolsep}{2pt}
\begin{tabularx}{\linewidth}{@{}>{\raggedright\arraybackslash}p{1.9cm}>{\raggedright\arraybackslash}p{3.0cm}>{\raggedright\arraybackslash}X>{\raggedright\arraybackslash}p{2.7cm}>{\raggedright\arraybackslash}p{1.9cm}>{\raggedright\arraybackslash}p{0.8cm}@{}}
\toprule
Dataset & Space id & Bands (Hz) & Feature families & Classifiers & Plans \\
\midrule
TUAB & tuab-2class-v1 & $\delta$ 1--4, $\theta$ 4--8, $\alpha$ 8--13, $\beta$ 13--30 & bandpower, covariance & LDA, logreg & 6 \\
TUEV & tuev-6class-v1 & raw, $\delta$ 1--4, $\theta$ 4--8, $\alpha$ 8--13, $\beta$ 13--30 & bandpower, bandpower5 & LDA, logreg & 5 \\
SEED & seed-3class-v2 & raw, $\delta$ 1--4, $\theta$ 4--8, $\alpha$ 8--13, $\beta$ 13--30, $\gamma$ 30--45, broad 7--30 & bandpower5, bandpower, covariance & LDA, logreg & 14 \\
TDBrain & tdbrain-2class-v1 & raw, $\delta$ 1--4, $\theta$ 4--8, $\alpha$ 8--13, $\beta$ 13--30 & bandpower, bandpower5 & LDA, logreg & 5 \\
ADFTD & adftd-3class-v1 & $\delta$ 1--4, $\theta$ 4--8, $\alpha$ 8--13, $\beta$ 13--30 & bandpower, covariance & LDA, logreg & 6 \\
BCIC-IV-2a & bcic2a-4class-v1 & $\mu$ 8--13, $\beta$ 13--30 & bandpower, csp & LDA, logreg & 5 \\
Workload & workload-3class-v1 & $\delta$ 1--4, $\theta$ 4--8, $\alpha$ 8--13, $\beta$ 13--30, $\gamma$ 30--45, broad 7--30 & bandpower & LDA, logreg & 12 \\
HMC & hmc-sleep-5class-v2 & raw, $\delta$ 0.5--4, $\theta$ 4--8, $\alpha$ 8--13, $\sigma$ 12--15, $\beta$ 15--30 & bandpower, bandpower5 & LDA, logreg & 5 \\
TUSL & tusl-3class-v1 & $\delta$ 1--4, $\theta$ 4--8, $\alpha$ 8--13, $\beta$ 13--30 & bandpower, covariance & LDA, logreg & 6 \\
\bottomrule
\end{tabularx}
\end{table}

\subsection{Metric Figures}
\label{app:metrics}

\begin{figure}[!htbp]
  \centering
  \includegraphics[width=0.67\linewidth]{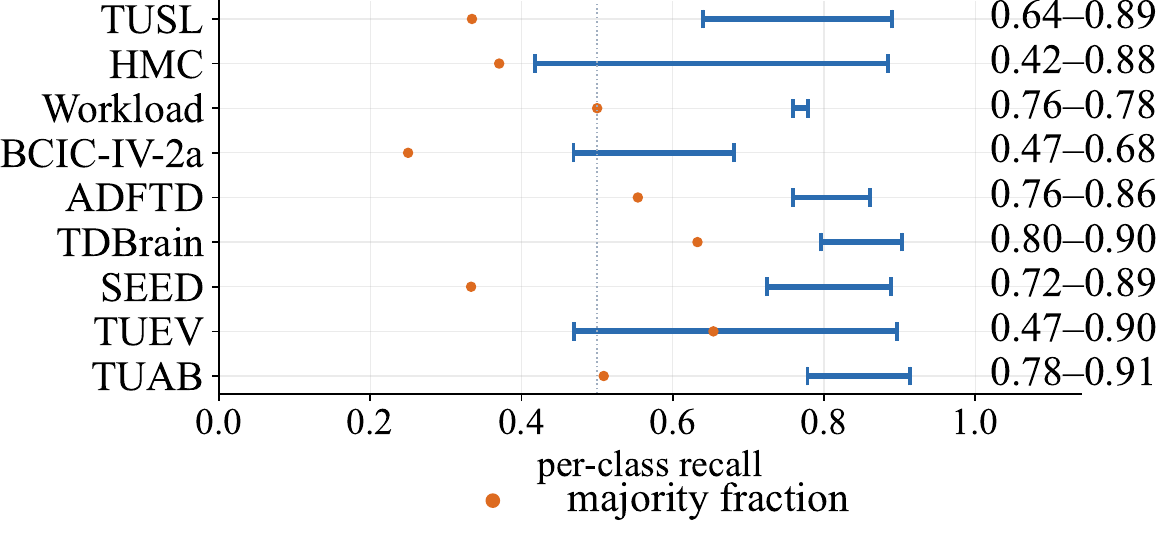}
  \caption{Per-class recall range (line ends are the minimum and maximum; the orange tick marks the majority-class fraction).}
  \label{fig:recall}
\end{figure}

\begin{figure}[!htbp]
  \centering
  \includegraphics[width=0.58\linewidth]{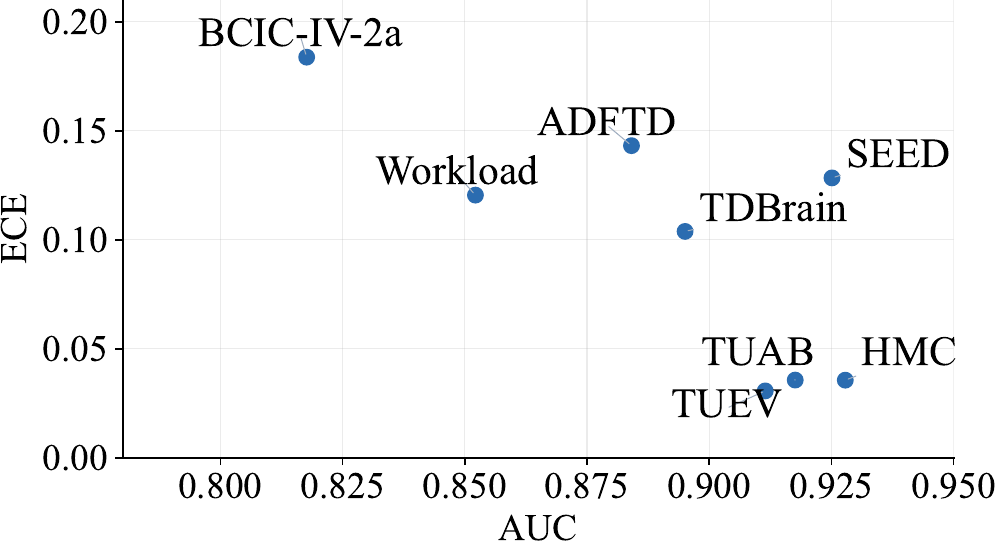}
  \caption{AUC versus ECE (TUSL has no calibrated probabilities and is not plotted).}
  \label{fig:calibration}
\end{figure}

Figures~\ref{fig:recall} and~\ref{fig:calibration} plot the metrics from Section~\ref{sec:metrics-detail}: the per-class recall range together with the majority-class fraction, and the relation between AUC and ECE.

\subsection{Execution Environment}
\label{app:env}

The system runs on the DeepSeek Harness (DSH) and its \texttt{analagent} experiment plugin. The plugin defines the run contract (spec, goal, stage and split, metrics), starts one cold session per role, and writes a per-run directory; the DSH version is recorded in every run's metadata, and the runs behind the reported results were produced with DSH 0.2.1-rc0.5, 0.2.2-rc0.1 and 0.2.2-rc0.3. Python is used only for the numeric analysis and the metric computation.

All five roles are fixed to the same configuration: provider \texttt{deepseek-official}, model \texttt{deepseek-flash} (DeepSeek-V4.1-Flash), temperature left at the model default (not overridden), the \texttt{native} headless tool set, the model-default context window, and \texttt{workspace-write} permission with the working directory \texttt{runs/<run\_id>/roles/<role>/}. The only intended difference between roles is the prompt (Section~\ref{sec:composition}). No budget cap is imposed and only the actual consumption is recorded, so we do not claim that the compared arms received equal budgets.

The numeric layer is Python 3.14.8 with NumPy 2.5.4, SciPy 1.18.1 and scikit-learn 1.9.1. Deep-learning dependencies (PyTorch 2.9.1 with CUDA 12.8 and Braindecode 2.0.0) are pinned by a lock file for the deep-learning side experiments; no result reported here uses them, and the numbers in Tables~\ref{tab_r1} and \ref{tab:metrics} are computed on CPU from cached features.

Experiments run on a single machine: an Intel Xeon Silver 4215R (16 vCPUs), 30 GiB of memory and an NVIDIA Quadro RTX 4000 (8 GB) under Ubuntu 26.04.1. Versions are pinned in a manifest and lock files that are checked before a run, and the API credentials are injected from the environment and never stored in the repository. Each run directory keeps the spec hash, the frozen plan, the split-manifest hash, the per-trial predictions and the environment versions, so every number in the tables can be replayed from the records.

\subsection{End-to-End Case: BCIC-IV-2a}
\label{app:case}

The final plan for BCIC-IV-2a is a complete example of ``knowledge $\rightarrow$ rules $\rightarrow$ plan $\rightarrow$ frozen run''. The task card first fixes the split (A01--05 for training, A06--07 for validation but unused, and A08--09 for one-shot test) and the preprocessing (0.3--40 Hz, 800 samples, 200 Hz). The knowledge hypotheses are that motor-imagery spatial information can be carried by covariance geometry (the Riemannian tangent space~\cite{congedo2017riemannian}) and that cross-subject covariance shift can be corrected by Euclidean alignment and CORAL~\cite{he2020euclidean,sun2016coral}. These hypotheses are written as rules and instantiated as a plan: the statistics of EA are taken from all unlabelled subject and session data, tangent-space features are followed by CORAL and self-training, and the classifier is LDA.

The plan is frozen before the run and recorded as a preregistration; the test set is scored once, giving 0.5851. The frozen file (\texttt{prereg.json}) records the split, preprocessing parameters, the scope of EA, and the configuration of CORAL and self-training, so a post-hoc check only needs to compare the frozen hash. This case shows that knowledge is not ``written into a prompt''; it is decomposed into checkable hypotheses, mapped to a reproducible plan, and run only once after freezing.

\subsection{System Evolution}
\label{app:evolution}

\begin{figure}[!htbp]
  \centering
  \includegraphics[width=0.5\linewidth]{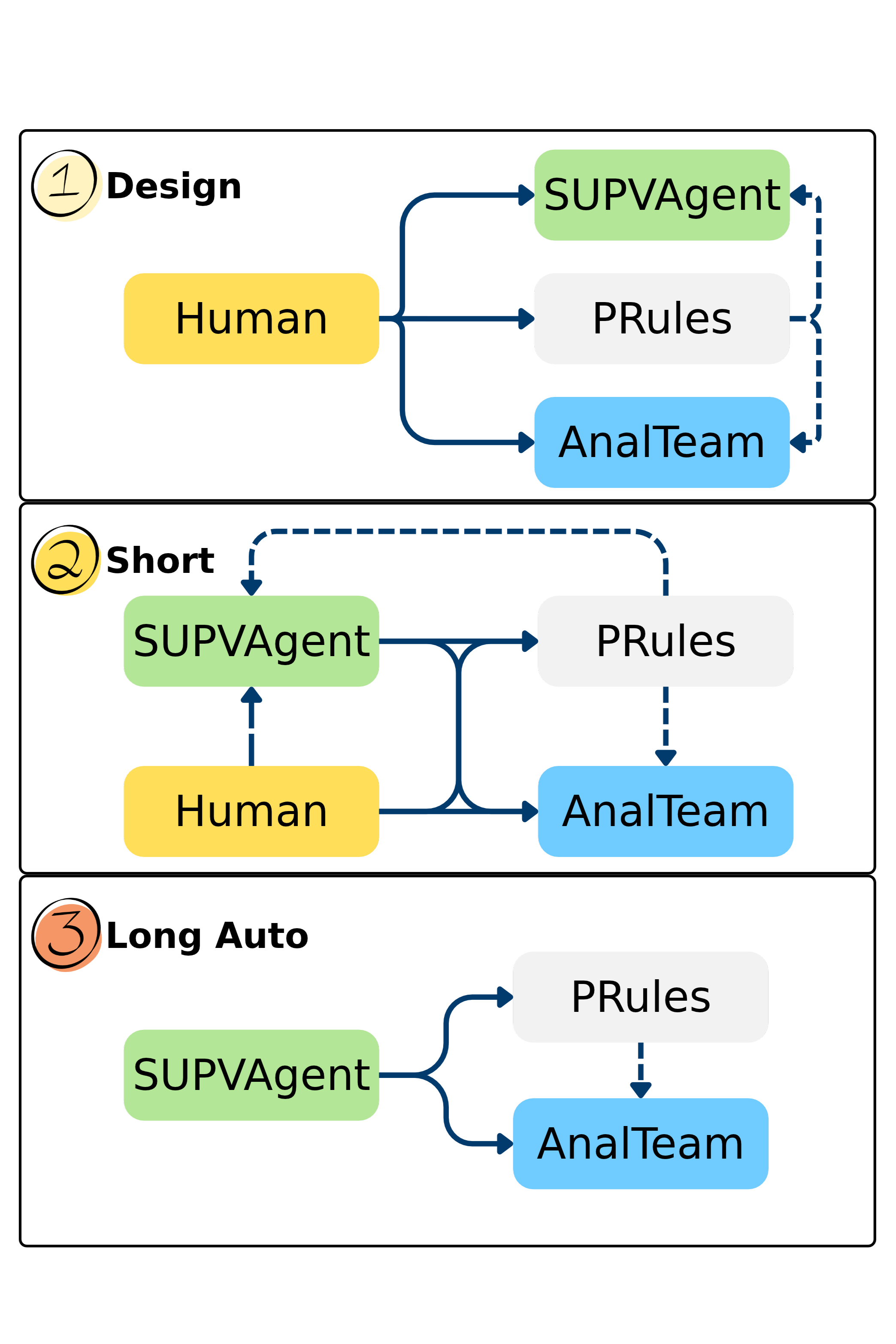}
  \caption{Three-phase evolution: the design phase builds the system and the project-level
  rules (PRules) by the human; the collaboration phase accumulates experience and memory on
  concrete tasks; the long-horizon phase lets the agents explore and optimise new tasks.}
  \label{fig:stages}
\end{figure}

The system comes to work and improve autonomously through rule-constrained control. The
process has three phases (Figure~\ref{fig:stages}). In the first phase the human designs the
full EEG-Council system and fixes the project-level rules (PRules), which constrain every
later run. In the second phase the human and the agents collaborate on a small set of concrete
tasks and accumulate experience and memory. In the last phase the agents explore new tasks on
their own and optimise automatically, with the human retaining approval of the project-level
rules.

\subsection{Observations on Human--Agent Collaboration}
\label{app:collaboration}

The project keeps a directory and metadata for every run. The repository currently contains 554 run directories and 208 EXP records, of which 549 runs are registered in \texttt{runs/INDEX.md}. In the wall-clock accounting of 2026-11-17, 235 runs had complete experiment notes and 77 recorded a wall-clock duration (the other 158 did not). The 46 recorded runs on the nine datasets total 7.83 h; adding runs for plugins, figures, and audits brings the total to 10.55 h. These are single-machine wall-clock times and exclude human design and agent planning; multi-process runs consume more core-hours. The numbers are therefore a lower bound on the machine time of the whole study, not a basis for direct comparison with GPU hours.

From the collaboration process, humans are mainly responsible for three things: approving preprocessing primitives and the rule library (or delegating that approval to an authorized agent), confirming the split and budget on the task card, and adjudicating rework when the auditors' vote fails. Agents are responsible for drafting rules, selecting plans inside the candidate space, executing runs, and writing results back to memory. Because every run, every rule, and every round of rework is kept in the directory and the ledger, ``which decisions were made by humans and which by agents'' can be checked item by item afterwards.

\section{Supplementary Tables, Definitions and Figures}
\label{app:supp}

This appendix collects the material moved out of the main text for space: the final plans, the
dataset scale and splits, the formal metric definitions, the detailed metric tables, the
traceability record, the ablation table, the audit findings and one additional cost figure.

\subsection{Final Plans per Dataset}
\label{app:plans}

\begin{table}[!htbp]
\centering
\caption{Final plan per dataset: feature extraction, additional processing (steps applied
after feature extraction) and classifier. The table reports the configuration actually used
for the reported number. The TUEV 166-d block comprises 160 band-wise centre features, 2 cross-channel synchrony features, and 4 event-channel features.}
\label{tab:f}
\normalsize

\setlength{\tabcolsep}{2.2pt}
\renewcommand{\arraystretch}{0.88}
\begin{tabular}{@{}>{\raggedright\arraybackslash}p{3.2cm}>{\raggedright\arraybackslash}p{4.8cm}>{\raggedright\arraybackslash}p{3.4cm}>{\raggedright\arraybackslash}p{2.2cm}@{}}
\toprule
Dataset & Feature extraction & Additional processing & Classifier \\
\midrule
TUAB~\cite{obeid2016tuh} & bandpower + spectral shape, 128-d & -- & HGB $300\times63$ \\
TUEV~\cite{obeid2016tuh} & morphology 224-d + band/synchrony 166-d & per-block scaling; equal-weight probability average & logreg $C{=}0.5$ \\
HMC~\cite{physionet2026hmc} & 4 EEG bandpower + context/ratios, 180-d & standard scaler & HGB $\oplus$ logreg, equal weight \\
Workload~\cite{zyma2019mentalarithmetic} & multi-scale tangent, 1,995-d & per-subject centering & logreg $C{=}3$ \\
BCIC-IV-2a~\cite{brunner2008bcic} & tangent 8--30\,Hz, 253-d & EA, CORAL, self-training & LDA \\
SEED~\cite{zheng2017seed} & bandpower, 310-d & per-subject$\times$session z & LDA \\
ADFTD~\cite{miltiadous2023adftd} & 5-band log bandpower, 190-d & per-subject z $\oplus$ mean & logreg \\
TUSL~\cite{vonweltin2018slowing} & 8 bipolar pairs $\times$ 5 bands, 40-d & standard scaler & SVC $C{=}3$ \\
TDBrain~\cite{vandijk2022tdbrain} & 5-band tangent 1,755-d + bandpower 130-d & -- & logreg $C{=}0.5$ \\
\bottomrule
\end{tabular}
\end{table}

\subsection{Dataset Scale and Splits}
\label{app:dataset-scale}

Table~\ref{tab:split} lists the split actually used for each dataset, and Table~\ref{tab:datasets} gives the corresponding reported pool, evaluation unit and protocol. Two practical difficulties make a strictly like-for-like comparison with previously reported numbers impossible. First, many published pipelines do not release their exact train/validation/test split; where a split is stated, it is often drawn with a random seed, so the resulting scores are split-dependent. Rather than adopting an arbitrary single partition, we tried several splitting protocols (full cross-validation, leave-one-subject-out, fixed subject-level partitions, and the split described by the original work where one is available) and report the protocol we actually use in each row of Table~\ref{tab:split}. Second, where open-source code or weights were available, we attempted a partial reproduction of the baselines; our reproduced numbers were lower than those reported by the original authors, probably because some training and preprocessing details are not fully documented. To avoid attributing a weaker re-implementation to a baseline, we quote the metrics as reported in the original papers. The cross-paper comparison should therefore be read as indicative rather than as a strictly protocol-matched head-to-head evaluation. For ADFTD we note that the released corpus contains Alzheimer's disease (AD), frontotemporal dementia and healthy-control recordings, whereas the protocol we compare against reports 65 subjects. Our partial reproduction and the reported 65-subject evaluation indicate that this benchmark is used in practice as a two-class task on those 65 subjects, 36 AD and 29 healthy controls (classes A and C, the same setting as Uni-NTFM); we therefore treat ADFTD as a 65-subject binary classification task.

\begin{table}[!htbp]
\centering
\caption{Data scale per dataset in the evaluation unit of Table~\ref{tab:datasets}, which also gives the actual evaluation units of the reported pool.}
\label{tab:scale}
\normalsize

\setlength{\tabcolsep}{2pt}
\begin{tabular}{@{}l*{9}{>{\centering\arraybackslash}p{1.38cm}}@{}}
\toprule
 & TUAB & TUEV & SEED & TDBr & ADFTD & BCIC & Work. & HMC & TUSL \\
\midrule
Scale & \makecell{2,990\\records} & \makecell{112,237\\windows} & \makecell{675\\clips} & \makecell{1,036\\records} & \makecell{65\\subjects} & \makecell{5,184\\trials} & \makecell{72\\files} & \makecell{151\\patients} & \makecell{299\\segments} \\
\bottomrule
\end{tabular}
\end{table}

\begin{table}[!htbp]
\centering
\caption{Split actually used for each dataset.}
\label{tab:split}
\normalsize

\renewcommand{\arraystretch}{1.18}
\setlength{\tabcolsep}{5pt}
\begin{tabularx}{\linewidth}{@{}>{\centering\arraybackslash}p{2.4cm}>{\centering\arraybackslash}p{3.4cm}>{\centering\arraybackslash}X@{}}
\toprule
Dataset & Unit & Split actually used \\
\midrule
TUAB & recording (patient) & full 5-fold (2,990 records) \\
TUEV & window (patient/file) & full 5-fold (112,237 windows) \\
SEED & clip (subject) & full 5-fold (675 clips / 15 subjects) \\
TDBrain & subject & fixed 70/30 (490 cases; 147 test) \\
ADFTD & subject & 65-subject LOSO \\
BCIC-IV-2a & trial (subject) & 5/2/2 subjects (A01--05 / 06--07 / 08--09) \\
Workload & window (subject) & 26/5/5 subjects \\
HMC & epoch (patient) & CSBrain 100/25/26 \\
TUSL & segment (patient) & 38-patient LOSO \\
\bottomrule
\end{tabularx}
\end{table}

\subsection{Metric Definitions}
\label{app:metric-defs}

Let $n_i=\sum_{j}N_{ij}$ be the number of true samples in class $i$, $m_i=\sum_{j}N_{ji}$ the number of predicted samples in class $i$, $n=\sum_i n_i$ the total number of samples, $N_{ij}$ the number of samples with true class $i$ and predicted class $j$, and $K$ the number of classes. Balanced accuracy, Cohen's $\kappa$ and macro-F1 are defined in Eqs.~\eqref{eq:ba}--\eqref{eq:macro-f1} of Section~\ref{sec:metrics}; the remaining quantities are defined here.

Balanced accuracy (BA) is the arithmetic mean of per-class recall, with chance level $1/K$~\cite{grandini2020metrics}:
\begin{equation}
\label{eq:ba}
\mathrm{BA}=\frac{1}{K}\sum_{i=1}^{K}\frac{N_{ii}}{n_i},\qquad R_i=\frac{N_{ii}}{n_i}.
\end{equation}

Cohen's $\kappa$ is agreement after removing chance agreement~\cite{viera2005kappa}:
\begin{equation}
\label{eq:kappa}
\kappa=\frac{p_o-p_e}{1-p_e},\qquad p_o=\frac{1}{n}\sum_{i=1}^{K}N_{ii},\quad p_e=\frac{1}{n^2}\sum_{i=1}^{K}n_i m_i.
\end{equation}

Macro-F1 first computes precision, recall, and F1 for each class and then averages over classes~\cite{grandini2020metrics}:
\begin{equation}
\label{eq:macro-f1}
F1_i=\frac{2P_iR_i}{P_i+R_i},\quad P_i=\frac{N_{ii}}{m_i},\quad \mathrm{macroF1}=\frac{1}{K}\sum_{i=1}^{K}F1_i.
\end{equation}

The majority-class fraction is the proportion of the largest true class and serves as a reference for the majority baseline:
\begin{equation}
\label{eq:majority}
\mathrm{maj}=\frac{\max_i n_i}{n}.
\end{equation}

For binary tasks AUC is the ROC AUC; for multi-class tasks it is the macro average of one-vs-rest ROC AUCs~\cite{hanley1982roc}. Here $s$ denotes the model score and $\mathbb{1}[\cdot]$ the indicator function:
\begin{equation}
\label{eq:auc}
\begin{aligned}
\mathrm{AUC}_k&=\frac{1}{n_k^{+}n_k^{-}}\sum_{a\in +}\sum_{b\in -}\mathbb{1}[s_a>s_b],\\
\mathrm{AUC}&=\frac{1}{K}\sum_{k=1}^{K}\mathrm{AUC}_k.
\end{aligned}
\end{equation}

ECE is computed over $B=15$ equal-width confidence bins of the top-label prediction~\cite{guo2017calibration}; $B_b$ is the set of samples falling into bin $b$, and $\mathrm{acc}$ and $\mathrm{conf}$ are the accuracy and mean confidence in that bin:
\begin{equation}
\label{eq:ece}
\mathrm{ECE}=\sum_{b=1}^{B}\frac{|B_b|}{n}\left|\mathrm{acc}(B_b)-\mathrm{conf}(B_b)\right|.
\end{equation}

The 95\% confidence interval of BA is obtained by 2{,}000 percentile bootstrap resamples over the clustering unit (patient or subject), resampling whole groups rather than individual samples~\cite{efron1979bootstrap}:
\begin{equation}
\label{eq:ci}
\mathrm{CI}_{95}=\left[Q_{2.5}\{\mathrm{BA}^{(g)}\}_{g=1}^{G},\;Q_{97.5}\{\mathrm{BA}^{(g)}\}_{g=1}^{G}\right],
\end{equation}
where $Q_{p}$ is the empirical quantile and $G=2000$. Datasets with fewer than 10 test clusters (BCIC and Workload) do not receive this interval.

\subsection{Detailed Metric Results}
\label{app:detail-metrics}

Table~\ref{tab:metrics} summarises the classification metrics for the nine datasets. For TUAB, BA is 0.846, $\kappa$ is 0.694, macro-F1 is 0.846, per-class recall ranges from 0.778 to 0.914, and the majority-class fraction is 0.509. For TUEV, BA is 0.674, $\kappa$ is 0.592, macro-F1 is 0.562, recall ranges from 0.469 to 0.896, and the majority-class fraction is 0.654. For SEED, BA is 0.791, $\kappa$ is 0.687, macro-F1 is 0.792, recall ranges from 0.724 to 0.889, and the majority-class fraction is 0.333. For TDBrain, BA is 0.850, $\kappa$ is 0.705, macro-F1 is 0.853, recall ranges from 0.796 to 0.903, and the majority-class fraction is 0.633. For ADFTD, BA is 0.810, $\kappa$ is 0.624, macro-F1 is 0.812, recall ranges from 0.759 to 0.861, and the majority-class fraction is 0.554. For BCIC-IV-2a, BA is 0.585, $\kappa$ is 0.447, macro-F1 is 0.585, recall ranges from 0.469 to 0.681, and the majority-class fraction is 0.250. For Workload, BA is 0.769, $\kappa$ is 0.538, macro-F1 is 0.769, recall ranges from 0.759 to 0.779, and the majority-class fraction is 0.500. For HMC, BA is 0.733, $\kappa$ is 0.665, macro-F1 is 0.720, recall ranges from 0.417 to 0.884, and the majority-class fraction is 0.370. For TUSL, BA is 0.763, $\kappa$ is 0.644, macro-F1 is 0.759, recall ranges from 0.640 to 0.890, and the majority-class fraction is 0.334. Across the nine datasets, TUEV has the lowest macro-F1 (0.562); HMC has the widest per-class recall range (0.417--0.884) and the lowest minimum recall (0.417).

AUC and ECE are included in Table~\ref{tab:metrics}. For TUAB, AUC is 0.918 and ECE is 0.036; TUEV, 0.912 and 0.031; SEED, 0.925 and 0.128; TDBrain, 0.895 and 0.104; ADFTD, 0.884 and 0.143; BCIC-IV-2a, 0.818 and 0.184; Workload, 0.852 and 0.121; HMC, 0.928 and 0.036; and TUSL, 0.871 with ECE unavailable. AUC is highest on HMC (0.928) and lowest on BCIC-IV-2a (0.818); ECE is lowest on TUEV (0.031) and highest on BCIC-IV-2a (0.184).

\subsection{Traceability Record}
\label{app:trace}

\begin{table}[!htbp]
\centering
\caption{Traceability chain for the ADFTD \texttt{0.810} result.}
\label{tab:trace}
\normalsize

\setlength{\tabcolsep}{5pt}
\begin{tabular}{@{}lll@{}}
\toprule
Trace item & Record & Location \\
\midrule
Reported number & \texttt{0.810} (Table~\ref{tab_r1}; dev LOSO) & Section~\ref{sec:comparison} \\
Run & EXP-178 & run directory \\
Run configuration & 1\,s / 256\,Hz; 190 features; logreg & \texttt{adftd\_spatial.json} \\
Knowledge & R-ADFTD-1/2 & rule library \\
Space version & ADFTD space of that round & run metadata \\
Preprocessing & no band-pass; 256\,Hz; 1\,s & frozen primitives \\
Split / result & 65-subject LOSO; \texttt{0.8099} & \texttt{adftd\_ci.json} \\
Run record & \texttt{run.log}; 601\,s & \texttt{timing.json} \\
\bottomrule
\end{tabular}
\end{table}

\subsection{Selection Reliability}
\label{app:ablation-details}

Selection reliability
also differs: the dev--test Spearman is 0.709 on SEED (K's plan ranks 3.6/27) but only 0.096 on
TUSL (14.2/60), where the selected plan is stable (all-band bipolar + SVM in 28/29 folds). On
SEED, K has higher ECE (0.141 vs 0.055) because LDA is overconfident; post-hoc calibration can
reduce this without changing the BA conclusion.

\subsection{Additional Figures}
\label{app:extra-figs}

\begin{figure}[!htbp]
  \centering
  \includegraphics[width=0.83\linewidth]{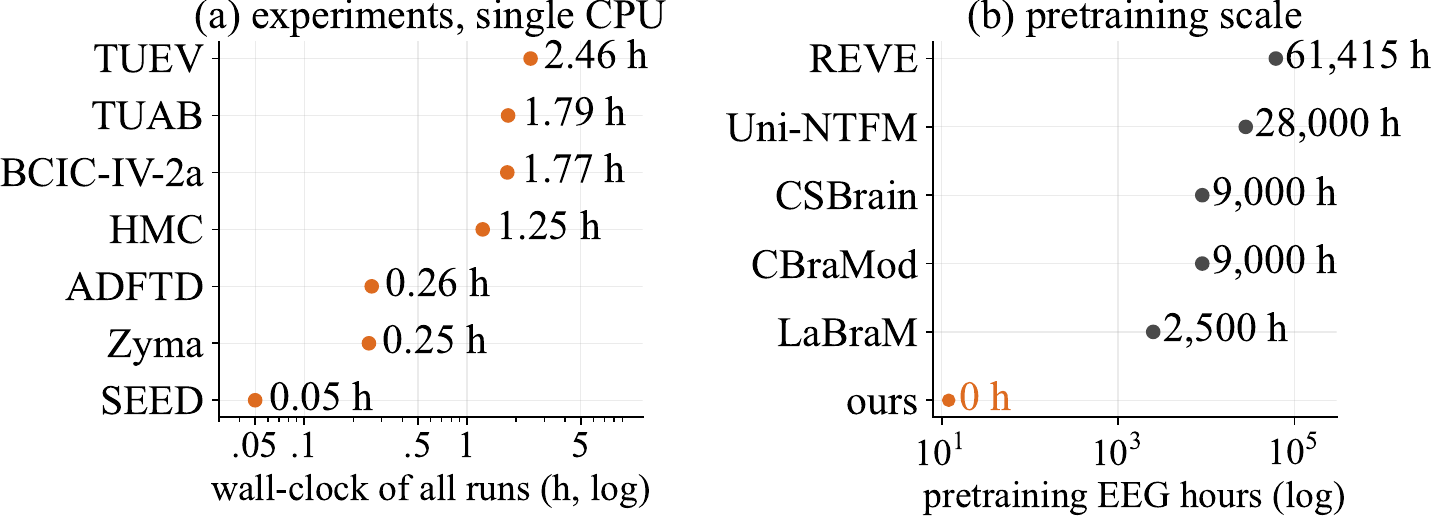}
  \caption{Training versus pretraining scale. Left: wall-clock hours of the timed runs per dataset (log axis); TUSL and TDBrain have no recorded timing. Right: reported pretraining data hours (log axis). The two panels use different units and serve only as cost context.}
  \label{fig:time}
\end{figure}

\subsection{Rule Audit: When Evidence Overturns a Rule}
\label{app:rule-audit}

The method rules are testable objects. All knowledge comes from papers and books in the field~\cite{pfurtscheller1999erd,ang2008fbcsp,blankertz2008optimizing,congedo2017riemannian}, and every behaviour traces to a concrete content entry. Rule auditing combines theoretical comparison with empirical checks, which can overturn a rule. On ADFTD, ``band-pass filtering followed by band-power extraction'' is standard practice~\cite{pfurtscheller1999erd,ang2008fbcsp}; however, after restricting the raw signal to 0.5--45 Hz, LOSO performance is only 0.5295/0.5265 (per-subject z/baseline) and adding a 50 Hz notch gives 0.4983/0.5191, both below the raw baseline 0.6601. The band-pass itself is therefore harmful, and this negative evidence was written back into the rule library: the gain of the derivatives is attributable to ASR/ICA artefact removal and re-referencing~\cite{abdou2026eegai}, not to filtering.

\subsection{Audit Findings}
\label{app:audit}

The in-loop Vote:AND gate caught 5 root causes (3 major) and the Supervisor's process audit caught 13 root
causes (7 major), so relying on that gate alone would miss 13/18 root causes (72.2\%). All
nine final results had at least one finding before the audit (six major), whereas the 29
negative results and 12 operational aborts recorded no scientific error. This statistic covers
only errors with an explicit finding: the 63 objects are an audit-enriched sample and are not a
base rate over the 549 runs. Figure~\ref{fig:audit-errors}
decomposes the errors by source, catcher and root cause.

\begin{table}[t]
  \centering
  \caption{Audit ablation over the 21 logged error events (independent root causes; major in
  parentheses).}
  \label{tab:audit-ablation}
  \normalsize
  \begin{tabular}{@{}l l c l@{}}
    \toprule
    Removed role & Catcher lost & Missed & Remaining \tabularnewline
    \midrule
    --- (none) & --- & 0/18 & process audit + role gate \tabularnewline
    Supervisor & process audit & 13/18 (72.2\%, 7 major) & role gate: 5/18 \tabularnewline
    Method + Evidence auditors & role gate & 5/18 (3 major) & process audit: 13/18 \tabularnewline
    \bottomrule
  \end{tabular}
\end{table}

\subsection{Standard Estimators}
\label{app:estimators}

Every primitive inside the candidate space keeps its standard definition; this appendix
collects the ones that appear in the selected plans. Band power is computed from the band-pass
signal $x_b(t)$ in band $b$ and log-transformed:
\begin{equation}
\label{eq:power}
P_b=\frac{1}{T}\sum_{t=1}^{T}x_b(t)^2,\qquad \phi_b=\log(P_b+\epsilon).
\end{equation}

Covariance and Riemannian tangent space (used by BCIC, Workload and others) project segment
covariances onto the tangent space at a reference point:
\begin{equation}
\label{eq:tangent}
\begin{aligned}
C&=\frac{1}{T-1}XX^{\top},\
\operatorname{Tan}(C)&=\operatorname{vec}\!\left(\log\left(C_{\mathrm{ref}}^{-1/2}\,C\,C_{\mathrm{ref}}^{-1/2}\right)\right).
\end{aligned}
\end{equation}

Euclidean alignment (EA) whitens every subject's covariance by a reference covariance estimated
from unlabelled data:
\begin{equation}
\label{eq:ea}
\bar C=\frac{1}{N}\sum_{i=1}^{N}C_i,\qquad
\tilde C_i=\bar C^{-1/2}C_i\bar C^{-1/2}.
\end{equation}

Subject-wise z-scoring estimates its mean and variance only from that subject's unlabelled
segments; no labels are used:
\begin{equation}
\label{eq:zscore}
\tilde\phi=\frac{\phi-\mu_{\mathrm{subj}}}{\sigma_{\mathrm{subj}}}.
\end{equation}

The linear arm is represented by LDA (logreg is analogous and omitted):
\begin{equation}
\label{eq:lda}
\hat y=\arg\max_{k}\left(w_k^{\top}\phi+b_k\right),\qquad w_k=\Sigma^{-1}\mu_k.
\end{equation}

\section{Algorithmic and Audit Details}
\label{app:algorithm}

This appendix expands the system structure of Section~\ref{sec:system} and
Figure~\ref{fig:asa}. It uses the notation of Section~\ref{sec:analysis-methods}: the rule
library is $R$, a task card is $\tau$, the frozen candidate space is $\Pi_\tau$ with plans
$\pi=(b,f,g,c,\theta)\in\Pi_\tau$, $\pi^\star$ is the selected plan, $S$ is the frozen split,
$\Phi_\sigma$ is the frozen preprocessing map indexed by the space version $\sigma$, and the
two in-loop audits are the predicates $\mu_m(\pi^\star)$ (method) and $\mu_e(r_{\pi^\star})$
(evidence) that enter the release gate of Eq.~\eqref{eq:gate}.

\subsection{Roles and responsibilities}
\label{app:roles}

The system has five agents: a Supervisor and four team roles (Coordinator, Analyst, Method
Auditor and Evidence Auditor). Their responsibilities are as follows.

\begin{table}[H]
\centering
\normalsize
\setlength{\tabcolsep}{4pt}
\caption{Roles and responsibilities of EEG-Council (Section~\ref{sec:system}).}
\label{tab:roles}
\begin{tabularx}{\linewidth}{@{}l X@{}}
\toprule
Role & Responsibility \\
\midrule
Supervisor & Independent supervisory agent; monitors the run and is the human--agent interface.
After Vote:AND, as part of the release step, it runs the process audit: it checks the run's
records against the task card (plan, split, budget, metrics, trace) and returns the result only
when no blocking finding remains. \\
Coordinator & Receives the data together with the Supervisor's guidance and produces an
analysis plan; packages the candidate result into a draft (card 12) and forwards it to the
release step. \\
Analyst & Executes the plan and produces a candidate report; also drafts candidate rules from
the corpus, which the Evidence Auditor reviews before an authorized agent or the human approves
and freezes them. \\
Method Auditor & Audits the plan for methodological soundness (splits, metrics) before
execution. \\
Evidence Auditor & Reviews the candidate rules and the candidate space for falsifiability of
the hypotheses and executability of the mapping; audits the candidate report for evidential
traceability, verifying the provenance chain of the trace. \\
Human or authorized agent & Approves and freezes the rule library and the preprocessing
primitives; approves the released result and retains final authority. \\
\bottomrule
\end{tabularx}
\end{table}

The five agents share one model, tool set, context setting and temperature; the only
difference between roles is their prompt (Section~\ref{sec:datasets}). Every hand-off is
recorded, so each message stays addressable and replayable. Humans are responsible for
approving the preprocessing primitives and the rule library (or delegating that approval to an
authorized agent), for confirming the split and the budget on the task card, and for
adjudicating rework when the auditors' vote fails; agents draft rules, select plans inside the
candidate space, execute runs and write results back to memory
(Appendix~\ref{app:collaboration}).

\subsection{Knowledge, rules and the frozen candidate space}
\label{app:knowledge}

The candidate space is constructed from knowledge. A task card records the dataset's signal
structure, its confounds, and a set of falsifiable hypotheses, each carrying literature or
domain evidence; through a hypothesis-to-space mapping the card specifies which bands, feature
families, processing steps and classifiers are admissible for testing those hypotheses. The
admissible bands $B_R$, feature families $F_R$, processing steps $G_R$ and classifiers $C_R$
are drawn from the rule library $R$, and the admissible set is
\begin{equation}
\Pi_\tau=\{\pi=(b,f,g,c,\theta):b\in B_R,\ f\in F_R,\ g\in G_R,\ c\in C_R,\ \theta\in\Theta_R\},
\qquad h(\Pi_\tau)=\mathrm{sha256}(\Pi_\tau),
\end{equation}
as stated in Eq.~\eqref{eq:plan}. Inside this space each primitive keeps its standard
definition; the estimators that appear in the selected plans are collected in
Appendix~\ref{app:estimators}. The Analyst may only select a plan id and fill parameters within
\texttt{prior\_range}; it cannot add primitives, write numerical routines, or revise a choice
after seeing evaluation results. Selection is frozen before evaluation, together with the
split and the budget, and recorded in the run metadata.

The candidate space is frozen before selection (\texttt{spaces/<id>.yaml} with a recorded
sha256), indexed by a version $\sigma$, and is reviewed independently for falsifiability of
the hypotheses and executability of the mapping; the Evidence Auditor reviews the space and
the human or an authorized agent approves it before analysis starts
(Figure~\ref{fig:space}). Every plan in the space therefore traces back to a hypothesis rather
than being an enumerated combination. The space is not fixed once and for all: as rules and
evidence evolve it can add or remove plans across rounds, each round freezing a new sha256.
The test set never participates in space iteration, and a reported result corresponds to the
space version of its round.

Space evolution starts from the initial candidate space constructed from the task card and the
rule library. In each round the space is frozen as a version with its sha256 hash; the Analyst
exhausts this frozen space on the development data alone (Eq.~\eqref{eq:select}) and reports a
result for that version. As rules and evidence evolve, a later round may add or remove plans
and freeze a new version. The test set never participates in this iteration; the version of
each round is kept in the run metadata and in the trace through $h(\Pi_\tau)$.

Rules are testable objects. All knowledge comes from papers and books in the field, and every
behaviour traces to a concrete content entry. Rule auditing combines theoretical comparison
with empirical checks that can overturn a rule; Appendix~\ref{app:rule-audit} gives one such
case. The Analyst drafts candidate rules from the corpus, the Evidence Auditor reviews them,
and an authorized agent or the human approves and freezes them (Section~\ref{sec:system}).

\subsection{Request-to-release protocol}
\label{app:protocol}

A single request is replayed through the five phases of Figure~\ref{fig:asa}; the cards
01--14 are the steps of the protocol.

\begin{enumerate}[leftmargin=*,itemsep=1pt,topsep=2pt]
  \item \textbf{Formulation and admissible specification} (phase 1, cards 01--04). The human
  lead asks whether the EEG may be analysed; the Supervisor confirms and the preprocessing
  pipeline is frozen. The task card records the signal, its confounds and the falsifiable
  hypotheses; the admissible mapping links each hypothesis to bands, feature families,
  filters and classifiers.
  \item \textbf{Space freeze and method gate} (phase 2, cards 05--06). The candidate space is
  indexed and frozen by a sha256 hash. The Method Auditor checks the split, the pre-registered
  metrics and the budget before execution (protocol verified), returning the verdict
  $\mu_m(\pi^\star)$.
  \item \textbf{Modeling and reporting} (phase 3, cards 07--09). Features (spectral bands,
  connectivity) and a shallow classifier (LDA, calibration, kernel SVM, tree ensemble) produce
  a report with BA, AUC and a trace; the Analyst executes the plan and emits the candidate
  report. The Coordinator schedules the plan and budget and packages the candidate result into
  a draft (card 12).
  \item \textbf{Evidence and consensus} (phase 4, cards 10--11). The Evidence Auditor verifies
  the provenance chain of the trace, returning the verdict $\mu_e(r_{\pi^\star})$;
  Vote:AND releases the case only when both the method and evidence audits pass.
  \item \textbf{Release and handoff} (phase 5, cards 12--14). The candidate result becomes the
  released result and is delivered to the user; the Supervisor's process audit is part of this
  release step (13).
\end{enumerate}

\begin{algorithm}[H]
\caption{Request-to-release protocol for one request (the five phases of Figure~\ref{fig:asa}).}
\label{alg:protocol}
\begin{algorithmic}[1]
\STATE \textbf{Phase 1:} formulation; preprocessing is frozen; the task card fixes the signal, confounds, falsifiable hypotheses and admissible mappings (cards 01--04).
\STATE \textbf{Phase 2:} $\Pi_\tau$ is indexed and frozen by a sha256 hash; the Method Auditor checks the split, pre-registered metrics and budget before execution and returns $\mu_m(\pi^\star)$ (05--06).
\STATE \textbf{Phase 3:} the Analyst executes the frozen plan and emits the candidate report with BA, AUC and trace $r_{\pi^\star}$; the Coordinator packages the candidate result into a draft (07--09, 12).
\STATE \textbf{Phase 4:} the Evidence Auditor verifies the provenance chain of the trace and returns $\mu_e(r_{\pi^\star})$; Vote:AND sets $v=\mu_m(\pi^\star)\wedge\mu_e(r_{\pi^\star})$, revising within \texttt{max\_revision\_rounds} when $v=0$ (10--11).
\STATE \textbf{Phase 5:} if $v=1$, the Supervisor's process audit checks the task card (plan, split, budget, metrics, trace); without a blocking finding the result is released and delivered, and an authorized agent or the human approves it (13--14).
\end{algorithmic}
\end{algorithm}

\subsection{The two in-loop audits and the release gate}
\label{app:audits}

The two audits are predicates on the plan and on the result (Eq.~\eqref{eq:gate}),
\begin{equation}
v=\mu_m(\pi^\star)\wedge\mu_e(r_{\pi^\star}),\qquad
\mathrm{out}(v)=\begin{cases}r_{\pi^\star}, & v=1,\\
\perp\ (\text{next plan}), & v=0,\end{cases}
\end{equation}
where the second branch consumes one unit of the budget $B$ and returns to the selection step
of Eq.~\eqref{eq:select}. Method and evidence audits examine different aspects.

\paragraph{Method audit (before execution).} The Method Auditor audits the plan for
methodological soundness: the split, the pre-registered metrics and the budget, before
execution. The frozen plan is the object of this audit; a verified protocol is the
precondition for running it (phase 2, card 06).

\paragraph{Evidence audit (before analysis and after the candidate report).} The Evidence
Auditor reviews the candidate rules and the candidate space before analysis: whether the
hypotheses are falsifiable, whether the mapping is executable, and whether the space admits
any test involvement. After execution it audits the candidate report for evidential
traceability, i.e.\ it verifies the provenance chain of the trace that every released result
carries (Eq.~\eqref{eq:trace}). The Evidence Auditor does not repair the report; the Analyst
produces a new candidate.

\paragraph{Vote:AND, revision and failure.} When both audits pass, Vote:AND advances the case
to the release step. Otherwise the case is sent back within the budget
\texttt{max\_revision\_rounds}, and exhausting this budget counts as a failure. A revised
candidate is audited again; the revision rounds and the verdicts are part of the run record.

\paragraph{Supervisor's process audit.} After Vote:AND, as part of the release step, the
Supervisor runs the process audit: it checks the run's records against the task card (plan,
split, budget, metrics, trace) and returns the result only when no blocking finding remains.
The process audit is part of the last step of result release, and the auditors' in-loop
Vote:AND gate is the step before it; the two catch different failures (Section~\ref{sec:audit-findings}).
The process audit is therefore part of the release condition, and it does not replace either
auditor's verdict. An authorized agent or the human approves the released result and retains
final authority; automatic approval, where used, is a delegation of that approval.

\subsection{Records, trace and scope}
\label{app:scope}

Every released result carries a trace
$\rho=(t,\pi^\star,\theta,v,h(\Pi_\tau),h(\Phi_\sigma))$ (Eq.~\eqref{eq:trace}); a report is
the pair $(M_{\mathrm{test}}(\pi^\star),\rho)$, the number and the record that produced it.
Every run records its rules, run configuration, split and metrics, so a result can be traced
item by item; every hand-off stays addressable and replayable. The frozen preprocessing map
$\Phi_\sigma$ is fixed together with the space version, and the signal is only transformed by
the frozen preprocessing primitives (Section~\ref{sec:analysis-methods}).

Three scope statements follow from the paper's design. First, ``independent'' audits mean the
two separate in-loop audits of the plan and of the result: the five agents share one model and
configuration, and roles differ only in their prompts (Section~\ref{sec:datasets}). Second,
the candidate space is finite and bounded by the rule and primitive vocabulary; it is not the
set of all combinations, and a plan outside it is not a property of the system. Third,
channel-attribution heatmaps and feature importances (Section~\ref{sec:attribution}) are
statements about the model and its evidence, not about biological or clinical mechanisms.

\end{document}